\documentclass[10pt,letterpaper]{article}
\usepackage{times}
\usepackage[textwidth=5.5in,textheight=9in,centering]{geometry}
\usepackage[authoryear,round]{natbib}
\setcitestyle{citesep={;},aysep={,},yysep={;}}
\usepackage{titlesec}

\titleformat{\section}{\large\scshape\raggedright}{\thesection}{1em}{}
\titleformat{\subsection}{\normalsize\scshape\raggedright}{\thesubsection}{1em}{}
\titlespacing*{\section}{0pt}{2ex}{1.5ex}
\titlespacing*{\subsection}{0pt}{1.8ex}{0.8ex}
\renewenvironment{abstract}
  {\begin{center}\large\scshape Abstract\end{center}\begin{quote}}
  {\end{quote}}

\author{Yihe Dong\textsuperscript{1}\thanks{\href{mailto:ydong@princeton.edu}{\nolinkurl{ydong@princeton.edu}}}\qquad
        Gage DeZoort\textsuperscript{1}\qquad
        Mufan Li\textsuperscript{2}\thanks{\href{mailto:mufan.li@uwaterloo.ca}{\nolinkurl{mufan.li@uwaterloo.ca}}}\\[0.5ex]
        \normalsize\textsuperscript{1}Princeton University\qquad
        \textsuperscript{2}University of Waterloo}
\date{}
\makeatletter
\renewcommand{\@maketitle}{%
  \begingroup
  \raggedright
  {\LARGE\scshape \@title\par}
  \medskip
  {\large\begin{tabular}{@{}l@{}}\@author\end{tabular}\par}
  \endgroup
}
\AtBeginDocument{\hypersetup{
  pdftitle={\@title},
  pdfauthor={Yihe Dong, Gage DeZoort, and Mufan Li}
}}
\makeatother

\usepackage{amsmath,amsfonts,bm}

\def\1{\bm{1}}

\DeclareMathAlphabet{\mathsfit}{\encodingdefault}{\sfdefault}{m}{sl}
\SetMathAlphabet{\mathsfit}{bold}{\encodingdefault}{\sfdefault}{bx}{n}

\usepackage{hyperref}
\hypersetup{hidelinks}
\usepackage{url}
\usepackage{graphicx}
\usepackage{float}
\usepackage{placeins}
\usepackage{xcolor}
\usepackage{booktabs}
\usepackage{amsthm}
\usepackage[noabbrev, capitalise]{cleveref}
\newtheorem{proposition}{Proposition}[section]
\newtheorem{desideratum}[proposition]{Desideratum}
\newtheorem{lemma}{Lemma}[section]

\definecolor{OliveGreen}{rgb}{0,0.6,0}

\title{Hyperparameter Transfer for Reinforcement Learning Post-Training}

\begin{document}

\maketitle

\begin{abstract}
% 
% Reinforcement learning (RL) based post-training in language models is known to be unstable and sensitive to hyperparameter tuning. 
% % 
% This setting is a great fit for hyperparameter transfer scaling methods, where tuning the hyperparameters on a small model for low compute cost yields a very good estimate for the optimal hyperparameters on a large model. 
% % 
% We first show that GRPO based RL methods do not fundamentally affect the scaling prescriptions as none of the components depend on depth and width. 
% % 
% We empirically verify the maximal update type desiderata are approximately satisfied at the beginning of both finetuning and RL training, especially compared to standard parameterizations. 
% % 
% Finally, we demonstrate hyperparameters, in particular the learning rate, do transfer across width and depth in RL post training on a variety of tasks. 

Reinforcement learning (RL) post-training of language models can be unstable and sensitive to hyperparameter choices, requiring extensive tuning that is particularly costly for larger models.
We investigate whether hyperparameters selected on a smaller model can transfer to wider and deeper models during RL post-training, with a focus on learning rate transfer.
We show the Group Relative Policy Optimization (GRPO) objective is compatible with the CompleteP feature-learning scaling prescription. 
Across diverse verifiable-reward tasks and models up to 3.6 billion parameters, the scaled parameterization supports notably more reliable hyperparameter transfer than the standard parameterization, with a wider shared range of high performing rates across widths and more consistent performance gain with respect to model size. 
These results support tuning on smaller models as a practical approach to reducing the hyperparameter search cost of RL post-training. Our code is publicly available at \url{https://github.com/princeton-pli/posttraining_hyperparameter_transfer}. 
\end{abstract}

\section{Introduction}
\label{sec:introduction}

As language models have grown enormously in size, the cost of training, and therefore the cost of repeating training runs for hyperparameter tuning, has become substantial~\citep{hoffmann2022training}. 
Hyperparameter transfer offers an appealing method to reduce this cost: we tune on a smaller model and use the resulting hyperparameters as an estimate of well-performing hyperparameters for a larger model.
\citet{yang2022tensorprogramsv} introduced this method and showed that transfer is possible when the two models are related by an appropriate scaling prescription. 
% 
% Depthwise transfer in residual networks likewise requires an appropriate scaling prescription~\citep{bordelon2023depthwise}.
% 
This method allows for a much cheaper search for hyperparameters since the model used for tuning can be kept significantly smaller, while the larger model can still yield improved performance. 

\begin{figure}[h]
    \vspace{-6pt}
    \setlength{\abovecaptionskip}{-8pt}
    \centering
    \includegraphics[width=.8\textwidth]{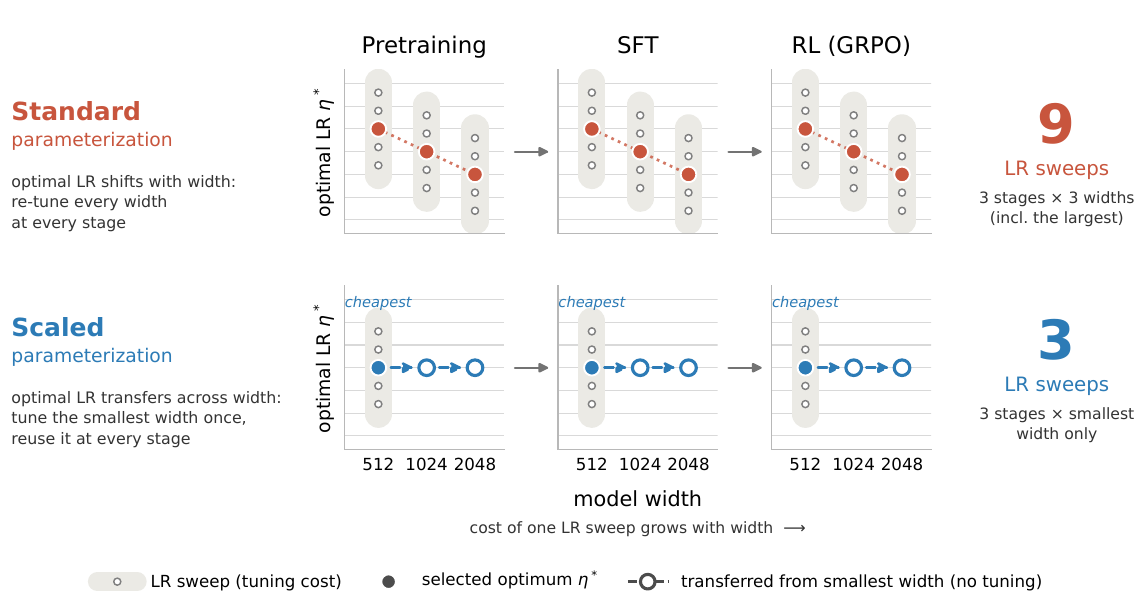}
    \caption{
    Scaled parameterization greatly reduces the tuning across different training stages.
    }
    \label{fig:overview}
    \vspace{-0pt}
\end{figure}

As the development of language models has progressed, reinforcement learning (RL) has become an increasingly important and computationally expensive part of training, as it requires repeated rollouts to evaluate and update the policy~\citep{ouyang2022training,shao2024deepseekmath,deepseekai2025deepseekr1}. 
Here, the challenge of finding well-performing hyperparameters is even more important, as RL post-training is known to be particularly unstable and sensitive to hyperparameters~\citep{ouyang2022training,yu2025dapo}. 
Indeed, in our experiments, an inappropriate choice of learning rate can cause the reward to collapse to zero.
Given the multi-stage nature of the training pipeline, it is unclear whether learning rate transfer can be applied to post-training, and if so, what scaling prescriptions are appropriate.
Therefore, our main question is 
\begin{center}
    \emph{Can hyperparameters tuned on smaller models transfer to wider and deeper models during RL post-training?}
\end{center}

A priori, there is no reason to expect that learning rate transfer should hold during RL post-training, as the training is in a new stage with different objectives and data.
In fact, the infinite-width feature-learning theory underlying these scaling prescriptions is typically limited to a fixed finite training horizon~\citep{yang2021feature}, whereas RL post-training begins only after extensive pretraining and supervised fine-tuning, when finite-width corrections are likely to be significant~\citep{bordelon2024finite,vyas2023feature}.
Indeed, when models are pretrained on 20 tokens per parameter, maximal update effects at the start of RL vary with width even under the scaled parameterization.
% 
% Indeed, we attempted to verify the maximal update type desiderata~\citep{yang2021feature,dey2025completep} at the beginning of both supervised fine-tuning and RL post-training, and found that they are not really satisfied, at least not nearly as well as in earlier stages of pretraining.
% 
Therefore, the existing maximal-update theory does not by itself predict whether or not learning rate transfer should hold during post-training.
Resolving this question requires both an analysis of how the RL objective scales with width and depth, and a characterization of training dynamics in multiple extended stages of training. 
We discuss more related works in \cref{sec:related-work}.

Our main contributions are as follows:
\begingroup
\setlength{\topsep}{2pt}
\setlength{\partopsep}{0pt}
\setlength{\itemsep}{2pt}
\setlength{\parsep}{0pt}
\setlength{\parskip}{0pt}
\begin{itemize}
    \item We analyze and show that a properly scaled parameterization, such as CompleteP~\citep{dey2025completep}, is compatible with hyperparameter transfer under the GRPO objective.
    % We analyze the GRPO objective and show that it is compatible with the feature-learning width and depth scaling prescription of CompleteP~\citep{dey2025completep}.
    %
    \item We show that maximal update effects during RL are more consistent across widths under the scaled parameterization, especially with fixed training horizon.
    \item Across diverse verifiable-reward tasks and models up to 3.6 billion parameters, we empirically verify that hyperparameters, with a focus on learning rate, transfer across model sizes much more reliably under feature-learning scaling than under standard parameterization.
    % 
    % We empirically verified that hyperparameters, in particular, learning rates, do transfer across width and depth in RL post-training on a variety of tasks, for models up to 1 billion parameters (at width 2048 and depth 8).
\end{itemize}
\endgroup

\begin{figure}[!h]
    \setlength{\abovecaptionskip}{-8pt}
    \centering
    \includegraphics[width=\textwidth]{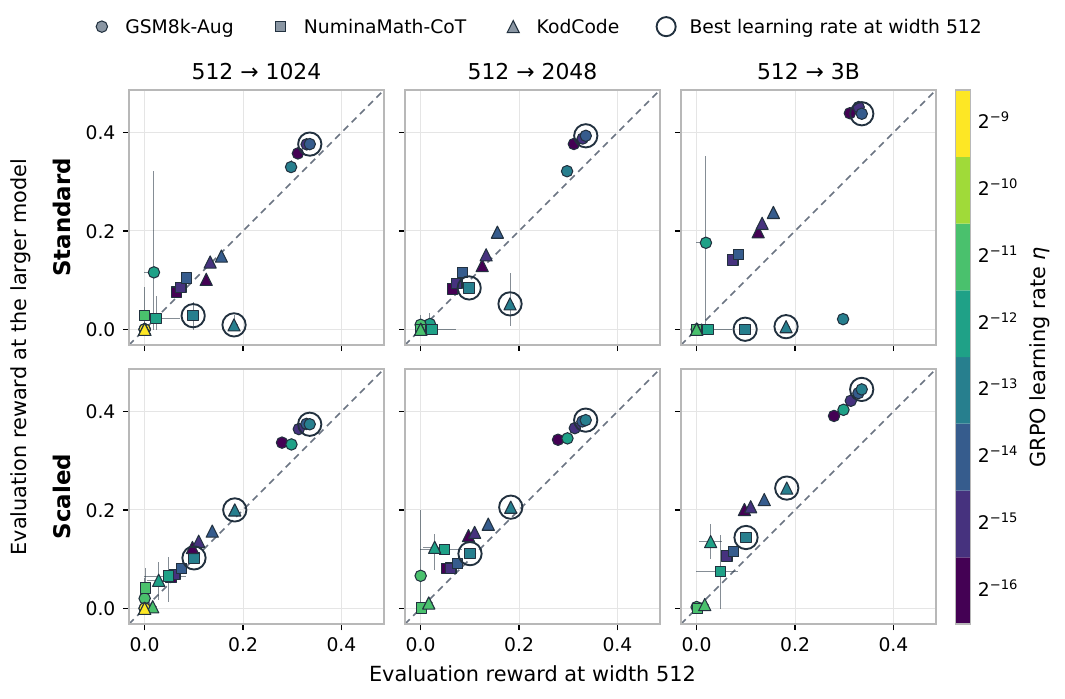}
    \caption{Points compare mean rewards at the same learning rate across sizes. Bars show the range across seeds. \textbf{Above the diagonal}, the larger model earns higher reward, indicating positive transfer. As seen, scaled parameterization enables much more consistent learning rate transfer.}
    \label{fig:regret-combined}
\end{figure}

As a summary, \Cref{fig:regret-combined} measures the reward lost by reusing the best learning rate at width 512 on a larger model, which shows that transfer is much more consistent under the scaled parameterization.

\section{Setup and Scaling Framework}
\label{sec:setup-scaling-framework}
% PLAN: Introduce the architecture and scaling prescription, then summarize
% the three training stages. Define diagnostics and transfer later.

We consider a decoder-only Transformer based on the Llama 3.2 architecture~\citep{meta2024llama32}.
Let $n$ denote the width, $d$ depth or number of Transformer blocks, $n_0$ its vocabulary size, and $n_h$
its attention-head dimension. The number of query heads is $n_{\mathrm{head}}=n/n_h$.
We assume that $n$ is divisible by $n_h$.

For a sequence $x=(x^1,\ldots,x^m)$, let $h_{\ell}^\alpha \in\mathbb{R}^n$ denote the representation of token $\alpha$ entering block $\ell$, and write $h_\ell=[h_{\ell}^1,\ldots,h_{\ell}^m]\in\mathbb{R}^{n\times m}$ for the matrix form. 
The embedding matrix $W_0\in\mathbb{R}^{n\times n_0}$ gives $h_{1}^{\alpha}=W_0 e^\alpha$, where $e^\alpha$ is the one-hot vector associated with token $x^\alpha$.
For $h,\gamma\in\mathbb{R}^n$, denote the RMSNorm output \citep{zhang2019rmsnorm} with gain $\gamma$ by
% \begin{equation}
%     ,
%     \label{eq:scaling-rmsnorm}
% \end{equation}
$h^{\mathrm{RN}}
    :=
    \gamma\odot h
    \left(
        \frac{1}{n}\lVert h\rVert_2^2+\varepsilon_{\mathrm{rms}}
    \right)^{-1/2}$
where $\varepsilon_{\mathrm{rms}}>0$. 

For $\ell=1,\ldots,d$, the attention weight matrices are $W_\ell^q,W_\ell^k,W_\ell^v,W_\ell^o\in\mathbb{R}^{n\times n}$. 
% 
% When key--value heads are shared, $W_\ell^k$ and $W_\ell^v$ denote effective full-width projections with repeated head blocks; only the distinct blocks are trainable.
% 
The gated MLP block~\citep{shazeer2020glu} has intermediate width $4n$, with $W_\ell^1,W_\ell^3\in\mathbb{R}^{4n\times n}$ and $W_\ell^2\in\mathbb{R}^{n\times 4n}$. 
We use the SiLU activation,
$\varphi(h)=\frac{h}{1+\exp(-h)}$ for scalar $h$ \citep{elfwing2018sigmoid}.

% Write $h_\ell^{\mathrm{RN}}$ for the RMSNorm of $h_\ell$ with gain $\gamma_\ell$, and $\bar h_{\ell+1}^{\mathrm{RN}}$ for
% the column-wise normalization of $\bar h_{\ell+1}$ with gain
% $\widetilde\gamma_\ell$. 

% With $W_{d+1}\in\mathbb{R}^{n_0\times n}$ and base-width scale $n_b$,
% the multihead block and readout are 

The architecture is summarized by the following recursion for $\ell \in [d]$ 
\begin{equation}
\begin{aligned}
    \bar h_{\ell+1}
    &=h_\ell+\frac{1}{d}W_\ell^o
        \left[(W_\ell^v h_\ell^{\mathrm{RN}})_j A_\ell^j\right]_{j=1}^{n_{\mathrm{head}}}, \quad 
    A_\ell^j
    =\operatorname{Softmax}\left(
        \frac{1}{n_h}
        (W_\ell^k h_\ell^{\mathrm{RN}})_j^\top
        (W_\ell^q h_\ell^{\mathrm{RN}})_j
    \right), \\
    h_{\ell+1}
    &=\bar h_{\ell+1}+\frac{1}{d}W_\ell^2
        \left(
            \varphi\left(W_\ell^1\bar h_{\ell+1}^{\mathrm{RN}}\right)
            \odot W_\ell^3\bar h_{\ell+1}^{\mathrm{RN}}
        \right) \,,
\end{aligned}
\label{eq:scaling-forward-map}
\end{equation}
and the output is $f(x)=\frac{n_b}{n}W_{d+1} h_{d+1}^{\mathrm{RN}}$. 

Here the subscript $j \in [n_{\mathrm{head}}]$ of a matrix $(Wh)$ selects its $j$-th block of $n_h$ rows to capture the $j$-th attention head. 
The activation $\varphi$ acts entry-wise, and $\operatorname{Softmax}$ is column-wise with causal masking, and the square brackets stack the head outputs vertically. 
In block $\ell$, $h_\ell^{\mathrm{RN}}$ is normalized column-wise with trainable gain $\gamma_\ell$, while $\bar h_{\ell+1}^{\mathrm{RN}}$ uses $\widetilde\gamma_\ell$. 
The final normalized state $h_{d+1}^{\mathrm{RN}}$ uses $\gamma_{d+1}$. 
All three gain vectors have width $n$, and $n_b$ is a constant base width. 

We suppress rotary position embeddings~\citep{su2021roformer} and the key--value head-sharing pattern~\citep{ainslie2023gqa} in the recursion, as neither is used in the scaling argument.

The main differences between the standard and scaled parameterizations are the residual and output multipliers, as well as the initialization and optimizer scalings. 
We summarize the details in Table~\ref{tab:scaling-prescriptions}. 

Here $a\in\{q,k,v,o,1,2,3\}$ is the superscript that denote the type of weight matrix, $1\leq\ell\leq d$ is the layer index, $n_b$ is the base width, and $T$ is the training horizon in optimizer steps. 
The scaling is equivalent to CompleteP~\citep{dey2025completep}. 
The scaled weight-decay factors use the optimizer-step horizon $T$, motivated by the training-horizon analysis of \citet{wang2025weightdecay}. 
The base optimizer values $\eta_b$, $\lambda_0$, and $\epsilon$ are specified for each parameterization and training stage. The scaled weight-decay entries assume that the configured base decay is $\lambda_0/T$; the optimizer does not divide by $T$ internally.

\begin{table}[ht]
    \centering
    \small
    \setlength{\tabcolsep}{5pt}
    \renewcommand{\arraystretch}{1.15}
    \begin{tabular}{@{}llcc@{}}
        \hline
        Category & Variable & Standard & Scaled \\
        \hline
        Multiplier
            & Residual Branch $h_{\ell+1}, \bar h_{\ell+1}$ & $1$ & $1/d$ \\
            & Output $f$ & $1$ & $n_b/n$ \\
        \hline
        Init. Variance
            & $W_0$ & $\sigma^2$ & $\sigma^2$ \\
            & $W_\ell^a$ & $\sigma^2$ & $\sigma^2 n_b/n$ \\
            & $W_{d+1}$ & $\sigma^2$ & $\sigma^2$ \\
            % & $\gamma$
            % & $\mathbf{1}$ & $\mathbf{1}$ \\
        \hline
        Learning Rate $\eta$
            & $W_0,W_{d+1}$ & $\eta_b$ & $\eta_b$ \\
            & $W_\ell^a$ & $\eta_b$ & $\eta_b n_b/n$ \\
            & $\gamma$
            & $\eta_b$ & $\eta_b$ \\
        \hline
        Weight Decay $\lambda$
            & $W_0$ & $\lambda_0$ & $0$ \\
            & $W_{d+1}$ & $\lambda_0$ & $\lambda_0/T$ \\
            & $W_\ell^a$ & $\lambda_0$ & $\lambda_0 n/(n_b T)$ \\
            & $\gamma$
            & $0$ & $0$ \\
        \hline
        AdamW $\epsilon$
            & $W_0,W_{d+1},\gamma_{d+1}$ & $\epsilon$ & $\epsilon n_b/n$ \\
            & $W_\ell^a,\gamma_\ell,\widetilde\gamma_\ell$
            & $\epsilon$ & $\epsilon n_b/(nd)$ \\
        \hline
    \end{tabular}
    \caption{Scaling prescriptions for the standard and scaled
    parameterizations. 
    The multiplier for standard parameterization is removing $1/d$ in the residual branch and $n_b/n$ in the output from \eqref{eq:scaling-forward-map}.}
    \label{tab:scaling-prescriptions}
\end{table}
\FloatBarrier

We consider a three stage training pipeline: pretraining, supervised fine-tuning (SFT), and RL post-training. 
Each model is initialized randomly and pretrained with an autoregressive next-token prediction objective. 
For each downstream task, supervised fine-tuning starts from a pretrained checkpoint and minimizes cross-entropy on response tokens.
Finally, we start RL post-training from the task specific fine tuned checkpoint, and optimizes verifiable rewards with Group Relative Policy Optimization (GRPO)~\citep{shao2024deepseekmath}. 

\section{Maximal Update Across Training Stages}
\label{sec:maximal-update-stages}

\citet{yang2021feature} introduced maximal update as a necessary condition for feature learning in the infinite-width limit. It specifies how much a weight update contributes to the change in a neuron's activation.
\citet{yang2022tensorprogramsv} use this principle to transfer hyperparameters across widths.
We use the depth-adjusted formulation of \citet{dey2025completep}.

\begin{desideratum}[Maximal Update]
\label{des:maximal-update}
Let $\Delta W = W_+ - W$ be the weight update of a parameter group $W$, and we let $\Delta_W h = h(W_+) - h(W)$ be the change in the neurons $h$ induced by the weight update of $W$ alone.
We say the parameterization satisfies \textbf{maximal update} if
\begin{equation}
    M_{W^a_\ell}(n) := \| \Delta_{W_\ell^a} h_{\ell+1} \|_{\mathrm{rms}}
    = \Theta(d^{-1/2}) \,, \quad
    \forall \ell \in [d], a \in \{ q,k,v,o,1,2,3 \} \,,
    \label{eq:maximal-update-effect}
\end{equation}
where the $\Theta(\cdot)$ is with respect to $d,n \to \infty$ and all other scales remain finite.
\end{desideratum}

Beyond being just a theoretically desired property in order to derive an infinite-width limit \citep{bordelon2022selfconsistent}, this also yields a practical diagnostic for hyperparameter transfer.
In particular, if we compare the maximal update measurements by increasing width at fixed depth, we should expect to see a nearly flat curve consistent with the desideratum's predicted width dependence.
This is a practical check that the implementation approximately realizes the intended width scaling.

\begin{figure}[t]
    \centering
    \includegraphics[width=0.9\textwidth]{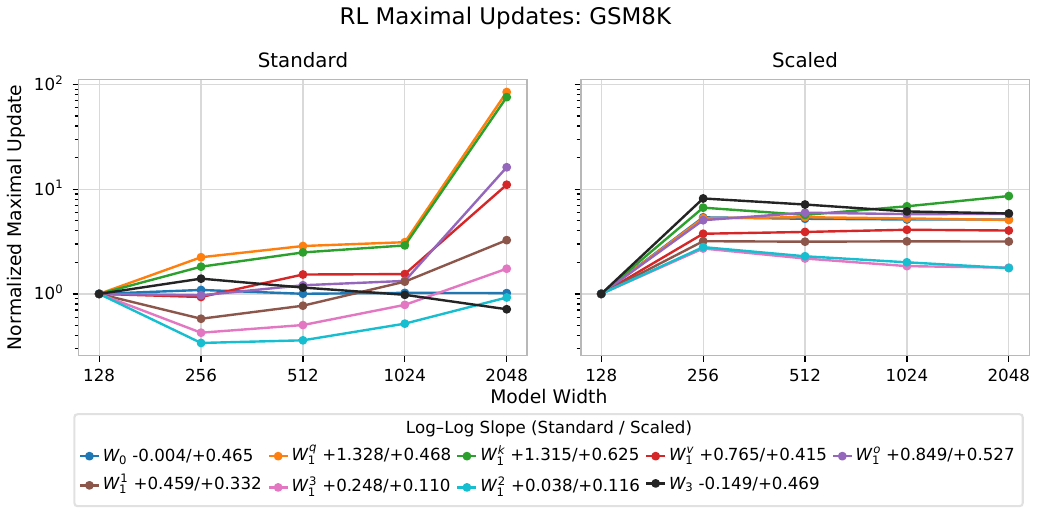}\par
    \includegraphics[width=0.9\textwidth]{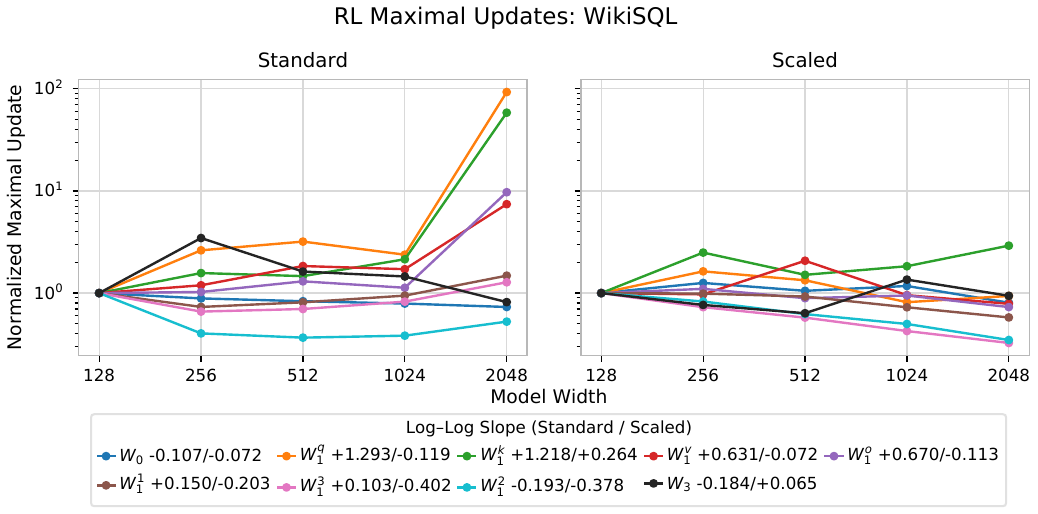}
    \caption{Maximal update effects during GRPO training, with a fixed pretraining horizon across widths. Each curve shows the update effect of one matrix relative to its value at width 128 under the same parameterization. A slope near zero indicates little dependence on width.}
    \label{fig:fixed-horizon-rl-maximal-update}
\end{figure}

We measure these effects during RL post-training on GSM8K-Aug and WikiSQL, using depth-two models pretrained for the same number of steps at every width.
On both tasks, the update effects are more consistent across widths under the scaled parameterization (\cref{fig:fixed-horizon-rl-maximal-update}).
For example, scaling reduces the log--log slope of the query projection's update effect from $1.33$ to $0.47$ on GSM8K-Aug and from $1.29$ to $-0.12$ on WikiSQL.
Appendix~\ref{app:maximal-update} reports the pretraining measurements and examines maximal update under a budget of 20 tokens per parameter, where wider models train for longer.
Appendix~\ref{app:early-rl-base-lr-boundaries} gives complementary evidence for learning rate transfer from sharpness measurements in that setting.

\FloatBarrier

\section{RL Objective Introduces no new width- or depth-dependence}
\label{sec:rl-objective-scaling}

We consider the token-averaged, optionally KL-regularized GRPO objective
$S_\beta$ defined in
\eqref{eq:grpo-token-objective}. Its rollout and clipping conventions,
together with the proof, are given in \cref{app:grpo-scaling-proof}.
Here $\nabla_f S_\beta$ collects the derivatives with respect to the
logits at all valid response-token positions. Our experiments use
$\beta=0$.

We state the scaling in probability over initialization, training, and rollout sampling. A nonnegative quantity is $O_{\mathbb{P}}(1)$ if it is bounded in probability, $\Omega_{\mathbb{P}}(1)$ if its reciprocal is bounded in probability, and $\Theta_{\mathbb{P}}(1)$ if both hold. These bounds allow constants to depend on a prescribed failure probability, but not on $n,d$.

\begin{samepage}
\begin{proposition}[GRPO Logit-Gradient Scaling]
\label{prop:grpo-scaling}
Fix $G,n_0\geq2$ and $\beta\geq0$. Suppose that the current and rollout policies, and the reference policy when $\beta>0$, satisfy the probabilistic forward bound in \cref{lem:forward-logit-bound}. Then
\begin{equation}
\|\nabla_f S_\beta\|_1=O_{\mathbb{P}}(1)
\quad\text{as }n,d\to\infty.
\label{eq:grpo-scaling-upper}
\end{equation}
If the token-averaged absolute advantage over unclipped tokens is $\Omega_{\mathbb{P}}(1)$, then
\begin{equation}
\|\nabla_f S_0\|_1=\Theta_{\mathbb{P}}(1)
\quad\text{as }n,d\to\infty.
\label{eq:grpo-scaling-conclusion}
\end{equation}
The two-sided conclusion extends to fixed $\beta>0$ if $\|\nabla_f S_\beta\|_1/\|\nabla_f S_0\|_1=\Omega_{\mathbb{P}}(1)$, with the ratio evaluated on the event where the reward-gradient norm is positive.
\end{proposition}
\end{samepage}

Indeed, this is a necessary condition for the scaling to yield learning rate transfer, as the logit gradients depending on width and depth would require additional corrections in the scaling.
The proof in \cref{app:grpo-scaling-proof} follows the importance-ratio
and log-policy-gradient calculation, with the clipping cases and token
normalization made explicit. 
Thus the RL objective introduces no new
width or depth factor into the loss-to-logit derivative. 

% If the CompleteP
% forward and backward scaling rules of \cref{tab:scaling-prescriptions}
% apply to such bounded derivatives and the AdamW moment states have
% compatible scaling, the same parameter-group prescription remains
% appropriate for the resulting updates. This conditional argument does
% not assert that the objective value, rollout distribution, optimizer
% history, or optimal learning rate is independent of model size.

\section{Learning Rate Transfer in RL Post-Training}
\label{sec:rl-hyperparameter-transfer}
% PLAN: Give the task-specific protocol, then compare selected-rate transfer
% across width, depth, and tasks against standard parameterization.

% \subsection{Experimental Protocol}
% PLAN: Finish task-specific model configurations, sweep grids, checkpoint
% selection, training budgets, and evaluation metrics for transfer.
We test learning rate transfer for RL on a variety of tasks, which we describe below.
Further details for these datasets can be found in Appendix~\ref{sec:dataset-links}. To study transfer across widths, we consider models with hidden dimensions 512, 1024, and 2048, all at depth 8. For the depth sweep on GSM8K-Aug, we fix the width at 256 and use 8, 16, 32, or 48 layers.

% \subsubsection{Datasets and Tasks}
\noindent\textbf{GSM8K.}
GSM8K evaluates multi-step arithmetic reasoning through grade-school word
problems~\citep{cobbe2021training}. We train on GSM8k-Aug, a synthetic
augmentation with structured arithmetic solution steps~\citep{deng2023implicit},
and use final-answer correctness as the reinforcement learning (RL) reward.

\noindent\textbf{Numina.}
We use NuminaMath-CoT, a mathematical reasoning corpus spanning school-level
exercises and competition problems, with chain-of-thought
solutions~\citep{li2024numinamath}. Supervised fine-tuning (SFT) learns these
solutions, while RL rewards correctness of the extracted final answer.

\noindent\textbf{Instruction following.}
We use prompts that combine up to
five automatically verifiable output constraints, including length, keyword,
and formatting requirements~\citep{pyatkin2025generalizing}.
SFT uses filtered Gemma-generated responses~\citep{unilu2026ifmulticonstraints},
and the RL reward is the fraction of constraints satisfied.

\noindent\textbf{KodCode.}
We study Python code generation from natural-language specifications using
the easy-difficulty subset of KodCode-Light-RL-10K~\citep{xu2025kodcode}.
SFT uses verified DeepSeek-R1 solution code, and a binary RL reward indicates
whether the generated program passes all associated unit tests.

\noindent\textbf{WikiSQL.}
WikiSQL pairs natural-language questions with SQL queries over individual
Wikipedia tables~\citep{zhong2017seq2sql}. Given a question, table title when
available, and column names and types, the model generates the canonical
SQL query; the RL reward is exact string match after case and whitespace
normalization and removal of trailing semicolons.

% \subsubsection{Training Pipeline}
% \label{sec:training-pipeline}
We study learning-rate transfer across model scale using a three-stage pipeline: pretraining, supervised fine-tuning (SFT), and reinforcement learning. 
We train decoder-only Transformers under either standard parameterization or CompleteP~\citep{dey2025completep}, retaining the chosen parameterization throughout all stages. All stages use AdamW~\citep{loshchilov2019decoupled} with linear warmup and cosine decay.
Under the standard parameterization, we tune the pretraining and SFT learning rates separately at each width.
Under the scaled parameterization, we tune both rates on the smallest model and use each stage's best base rate $\eta_b$ at all larger sizes, with the prescribed scaling for each parameter group.

\noindent\textbf{Pretraining.}
We initialize models from scratch and optimize the autoregressive
next-token prediction objective on
FineWeb-Edu~\citep{penedo2024fineweb}. We use the Llama-3.2 tokenizer and
pack documents sequences of 2,048
tokens each, masking predictions across segment boundaries. We study both the fixed and the variable pretraining horizon settings, allocating 20 pretraining tokens per parameter for the latter. 
Results presented  are under the fixed horizon setting unless otherwise noted.
For the sweeps on KodCode, GSM8K-Aug, and NuminaMath-CoT in \cref{fig:regret-combined}, we pretrain each model on 10 billion tokens.
To test transfer at a realistic combination of width, depth, and head count, we use the official Llama 3.2 3B architecture~\citep{meta2024llama32} for our largest model (width 3072, 28 layers, 24 query heads, and 8 key-value heads).
We untie the embedding and unembedding weights so we can scale them independently, bringing the total to 3.6B parameters.
We use each model's pretrained checkpoint for task-specific SFT runs.

\noindent\textbf{Supervised finetuning.}
For each downstream task, we finetune the pretrained model on
prompt--response pairs by minimizing cross-entropy over response tokens
only, masking prompt and padding tokens. All model parameters remain
trainable. The task-specific SFT checkpoint initializes the corresponding
reinforcement-learning sweep.

\noindent\textbf{Reinforcement learning.}
We apply Group Relative Policy Optimization
(GRPO; \citealp{shao2024deepseekmath}) with task-specific verifiable
rewards. For each prompt, we sample $G=8$ completions at temperature
$1$ and compute group-normalized advantages
$A_i=(r_i-\bar r)/(\operatorname{std}(r_{1:G})+\delta)$, where $r_i$ is
the completion reward and $\delta>0$ ensures numerical stability.
We optimize the clipped policy objective with clipping threshold $0.2$
and DAPO-style token-level loss averaging~\citep{yu2025dapo}, using one
optimization iteration per rollout batch and no KL regularization.

\noindent\textbf{Assessing transfer.}
For each task, model size, and parameterization, all GRPO learning-rate
candidates start from the same task-specific SFT checkpoint and use the
same data and training budget. We assess RL learning-rate transfer by
comparing held-out task reward as a function of $\eta_b$ across model sizes.

All training runs are done on 2 to 8 H100 GPUs, with $\approx$15,000 GPU hours of training. Further training details can be found in Appendix~\ref{sec:training-details}.

% \subsection{Transfer of Selected Learning Rates}
% PLAN: Compare small-model-selected rates with each larger model's own
% sweep optimum; state task-specific exceptions and sweep-grid limitations.
% We select the best GRPO learning rate at width 512 separately for each parameterization and compare its reward with the best observed reward at width 1024. 
% % 
% Table~\ref{tab:grpo-transfer-range-log-lr} shows very good
% transfer under both parameterizations on three tasks. 
% % 
% KodCode is the clear exception: the standard parameterization retains substantially less reward
% at the transferred rate, while the scaled parameterization retains its peak
% reward. Some width-2048 sweeps do not include the selected width-512 rate,
% so the table is restricted to width 1024.

\begin{figure}[!htbp]
    \setlength{\abovecaptionskip}{-8pt}
    \centering
    \includegraphics[width=\textwidth]{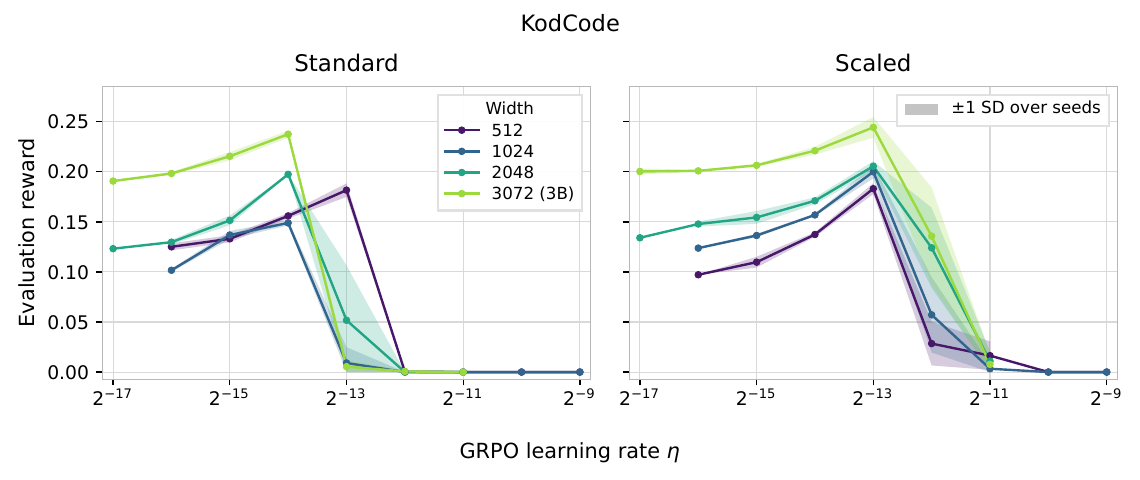}
    \caption{GRPO learning-rate sweeps on KodCode. The scaled models peak at $2^{-13}$ at all four sizes.}
    \label{fig:kodcode-grpo-lr-transfer}
\end{figure}

\begin{figure}[!htbp]
    \setlength{\abovecaptionskip}{-8pt}
    \centering
    \includegraphics[width=\textwidth]{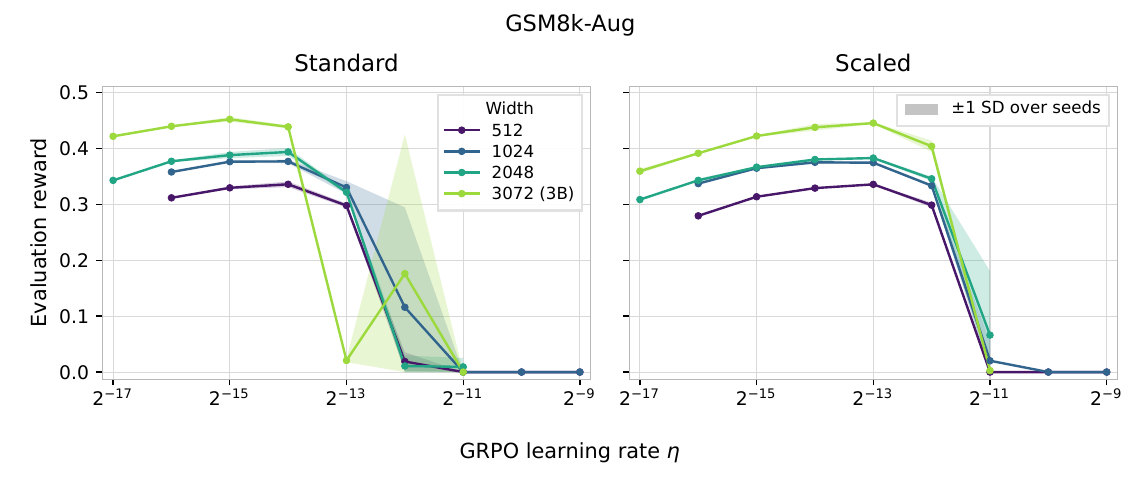}
    \caption{GRPO learning-rate sweeps on GSM8K-Aug. Under both parameterizations, the best rate at width 512 remains near the reward peak on each larger model.}
    \label{fig:gsm8k-grpo-lr-transfer}
\end{figure}

\begin{figure}[!htbp]
    \setlength{\abovecaptionskip}{-8pt}
    \centering
    \includegraphics[width=\textwidth]{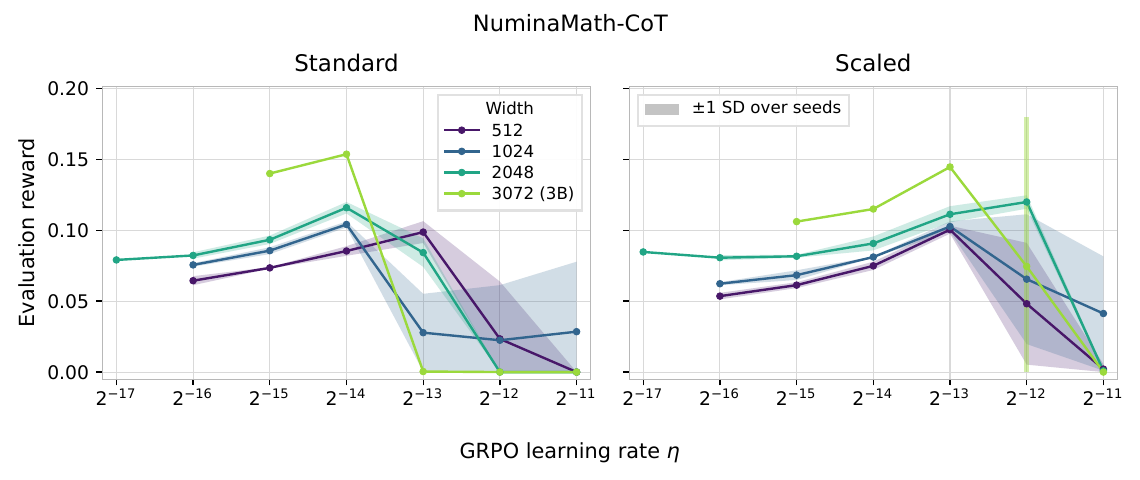}
    \caption{GRPO learning-rate sweeps on NuminaMath-CoT. The best standard rate shifts from $2^{-13}$ at width 512 to $2^{-14}$ on all three larger models.}
    \label{fig:numina-grpo-lr-transfer}
\end{figure}

\Cref{fig:kodcode-grpo-lr-transfer,fig:gsm8k-grpo-lr-transfer,fig:numina-grpo-lr-transfer} show the learning-rate sweeps for KodCode, GSM8K-Aug, and NuminaMath-CoT. Lines show mean reward across seeds, and bands indicate one standard deviation on either side of the mean.
Under the scaled parameterization, the learning rate selected at width 512 and depth 8 attains the best observed reward on all tasks studied at width 3072 and depth 28 (\cref{tab:mean-regret-all-tasks}).

Table~\ref{tab:mean-regret} studies regret under hyperparameter transfer across tasks. Regret / SD expresses the reward gap in units of its standard deviation across seeds. Normalized regret expresses the same gap as a percentage of the larger model's reward at the transferred rate.
As seen, the mean normalized regret stays at or below $1.56\%$ under scaling, while being orders of magnitude higher under the standard parameterization. Table~\ref{tab:mean-regret-all-tasks} in Appendix~\ref{app:grpo-lr-sweeps} gives the per-task regret and compares the reward at the selected rate with the best observed reward.

\begin{table}[t]
    \centering
    \caption{Mean regret from transferring the width-512 learning rate on NuminaMath-CoT, GSM8K-Aug, KodCode, WikiSQL, and Instruction Following. Each task has equal weight. Table~\ref{tab:mean-regret-all-tasks} contains additional per-task results.}
    \label{tab:mean-regret}
    \small
    \setlength{\tabcolsep}{5pt}
    \begin{tabular}{lrrrrrr}
        \toprule
        & \multicolumn{2}{c}{Width 1024}
        & \multicolumn{2}{c}{Width 2048}
        & \multicolumn{2}{c}{Width 3072 (3B)} \\
        \cmidrule(lr){2-3}\cmidrule(lr){4-5}\cmidrule(lr){6-7}
        Metric & Standard & Scaled & Standard & Scaled & Standard$^{\dagger}$ & Scaled \\
        \midrule
        Regret / SD $\downarrow$
            & 2.32 & \textbf{0.04}
            & 1.12 & \textbf{0.24}
            & 9.18 & \textbf{0.00} \\
        Normalized regret $\downarrow$
            & $362.95\%$ & \textbf{0.04\%}
            & $63.86\%$ & \textbf{1.56\%}
            & $1{,}068.96\%$ & \textbf{0.00\%} \\
        \bottomrule
    \end{tabular}
    \vspace{3pt}
\end{table}

We also quantify the high-reward range shared across widths and containing the rate selected at width 512 (Table~\ref{tab:grpo-transfer-range-log-lr}).
The scaled parameterization has a wider range on all five tasks at the 80\% threshold and on three at the 90\% threshold. On KodCode, only the scaled parameterization retains a shared range at both thresholds.
Appendix~\ref{app:grpo-lr-sweeps} shows the instruction-following and WikiSQL sweeps.

\begin{table}[!ht]
    \centering
    \begin{tabular}{lrrrr}
        \hline
        & \multicolumn{2}{c}{80\% of peak $\uparrow$} & \multicolumn{2}{c}{90\% of peak $\uparrow$} \\
        Task & Standard & Scaled & Standard & Scaled \\
        \hline
        GSM8K-Aug & 3.02 & \textbf{4.14} & \textbf{2.71} & 2.48 \\
        Instruction following & 3.41 & \textbf{3.50} & \textbf{2.18} & 1.69 \\
        KodCode & 0.00 & \textbf{0.98} & 0.00 & \textbf{0.39} \\
        NuminaMath-CoT & 1.20 & \textbf{1.79} & 0.61 & \textbf{1.03} \\
        WikiSQL & 3.73 & \textbf{4.27} & 3.52 & \textbf{3.94} \\
        \hline
    \end{tabular}
    \caption{Transfer range in $\log_2\eta_b$. For the indicated threshold
    $p$ and each width $n$, let $I(n)$ be the largest interval containing the
    width-512 best observed rate on which width $n$ achieves at least $p$ of
    its own best observed reward. The intersection $I$ of $I(512)$, $I(1024)$,
    and $I(2048)$ has reported length $\log_2(\max I/\min I)$, or zero if
    empty. Interval boundaries are interpolated linearly in $\log_2\eta_b$
    within the shared swept domain.}
    \label{tab:grpo-transfer-range-log-lr}
\end{table}

% \begin{table}[t]
%     \centering
%     \caption{Reward at the width-512-selected GRPO learning rate, as a
%     percentage of the best reward in the width-1024 sweep. Values describe
%     the plotted sweeps for each parameterization. \yd{Remove this table now that we have the transfer range table?}}
%     \label{tab:grpo-lr-transfer-1024}
%     \begin{tabular}{lrr}
%         \hline
%         Task & Standard (\%) & Scaled (\%) \\
%         \hline
%         GSM8K-Aug & 99.4 & 98.4 \\
%         Instruction following & 99.6 & 99.0 \\
%         KodCode & 44.0 & 100.0 \\
%         NuminaMath-CoT & 100.0 & 100.0 \\
%         WikiSQL & 99.6 & 99.5 \\
%         \hline
%     \end{tabular}
% \end{table}

% \subsection{Transfer Across Depth}

\begin{figure}[!h]
    \setlength{\abovecaptionskip}{-8pt}
    \centering
    \includegraphics[width=\textwidth,trim=0 0 0 0bp,clip]{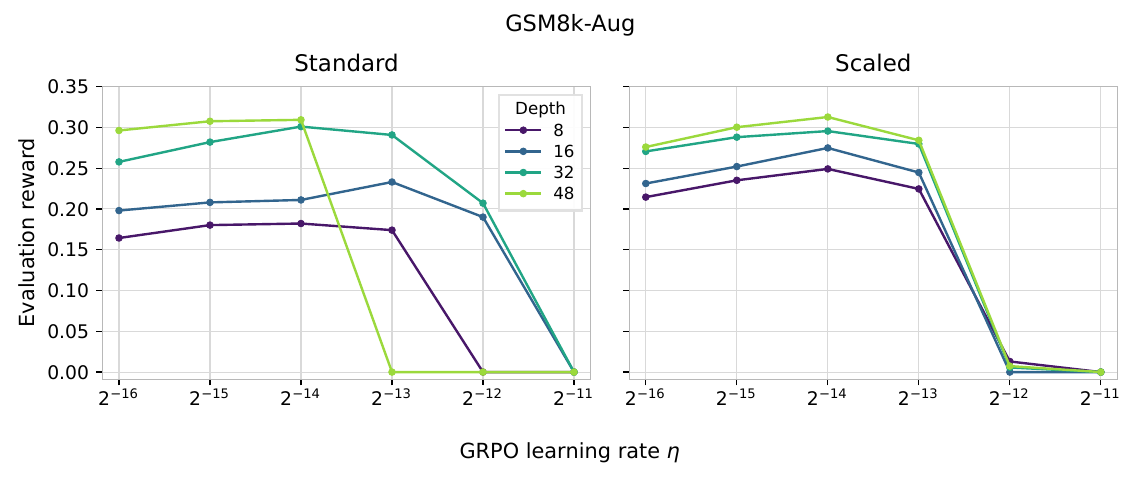}
    \caption{
    GRPO learning-rate sweeps across depths on GSM8K-Aug at width 256 under the standard (left) and scaled (right) parameterizations.
    }
    \label{fig:gsm-grpo-lr-transfer-depth}
\end{figure}

Figure~\ref{fig:gsm-grpo-lr-transfer-depth} studies depth transfer in GSM8K-Aug at depths 8, 16, 32, and 48, all with width 256. As seen, the collapse boundary is much more consistent for scaled than for standard parameterization, and the region of optimal learning rate is the same for scaled across depths, while standard parameterization exhibits larger variations.

\subsection{Transfer beyond learning rate}

\begin{figure}[!h]
    \setlength{\abovecaptionskip}{-8pt}
    \centering
    \includegraphics[width=\textwidth,trim=0 0 0 0bp,clip]{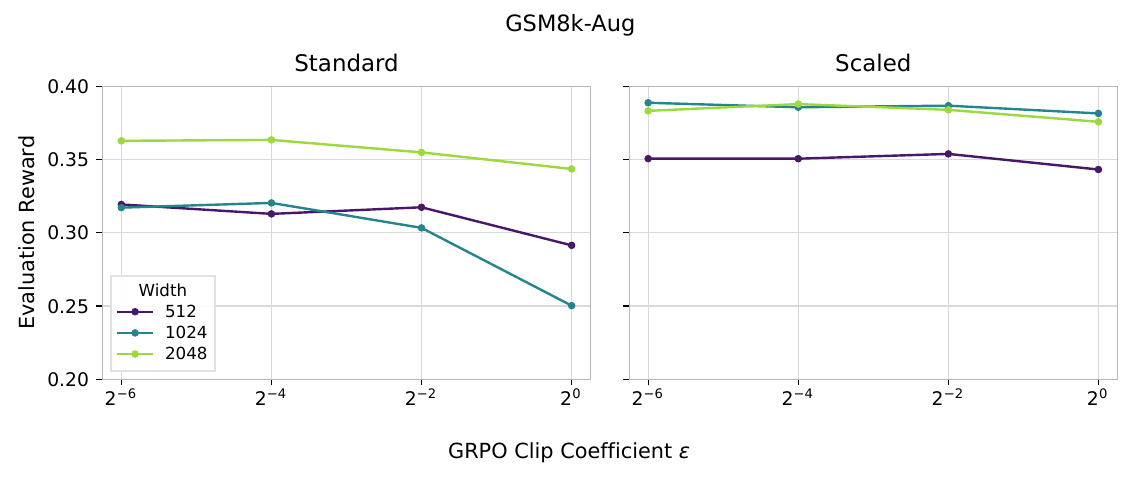}
    \caption{GRPO clipping-coefficient sweeps on GSM8K-Aug under standard (left) and scaled (right) parameterizations. The scaled parameterization broadens the high-reward range shared, and yields more consistent behaviors, across widths.  
    }
    \label{fig:clip-coef-transfer-gsm}
\end{figure}

\begin{figure}[!h]
    \setlength{\abovecaptionskip}{-8pt}
    \centering
    \includegraphics[width=\textwidth,trim=0 0 0 0bp,clip]{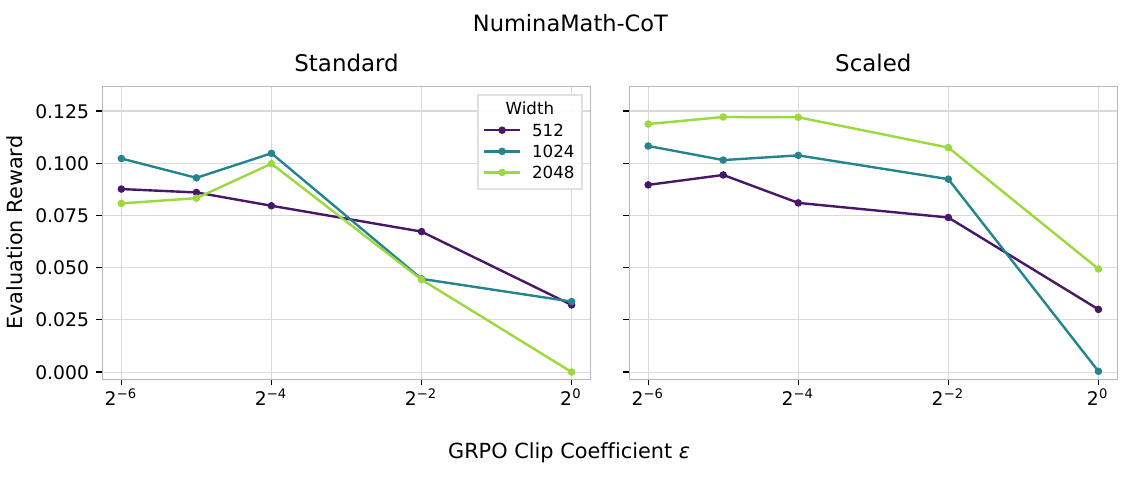}
    \caption{GRPO clipping-coefficient sweeps on NuminaMath-CoT under standard (left) and scaled (right) parameterizations. 
    }
    \label{fig:clip-coef-transfer-numina}
\end{figure}

We next examine whether the benefits of the scaled parameterization extend beyond learning-rate transfer by sweeping the GRPO clipping coefficient $\varepsilon$ across model widths. Figures~\ref{fig:clip-coef-transfer-gsm} and~\ref{fig:clip-coef-transfer-numina} show that, compared with the standard parameterization, the scaled parameterization maintains high evaluation reward over a broader range of clipping coefficients shared across widths. Under the scaled parameterization, reward is nearly constant over the tested range on GSM8K-Aug, although substantial degradation remains at the largest clipping coefficient on NuminaMath-CoT. These results suggest that scaling can also facilitate clipping-coefficient transfer, allowing coefficients selected on smaller models to remain effective at larger widths.

\section{Discussion}
\label{sec:discussion}

The main practical question we are addressing in this work is whether a learning rate selected on a small network remains useful when applied to a larger network, where training is significantly more expensive. 
The performance of this learning rate transfer approach for standard parameterization is task dependent, as some tasks show a fairly stable learning rate range across widths, while others such as GSM8K-Aug and KodCode show a weaker range (see \cref{tab:grpo-transfer-range-log-lr}).

With scaled parameterization, learning rates chosen for good performance on a small model remains effective for larger models on all five tasks, making tuning small models a reliable way to set learning rates.
In particular, we observe that the scaled parameterization retains a wider high-reward range across widths on all five tasks at the 80\% threshold, and on three tasks at the 90\% threshold (\cref{tab:grpo-transfer-range-log-lr}).
The stability provided by the scaled parameterization is particularly reassuring for large scale post-training, where the cost is high and the performance is highly sensitive to the learning rate.

Our analysis gives a reason to expect this behavior in RL. 
Under the conditions of \cref{prop:grpo-scaling}, the GRPO objective preserves the width and depth scaling. 
With a fixed pretraining horizon, the scaled parameterization gives more consistent maximal update effects across widths during RL on both GSM8K-Aug and WikiSQL (\cref{fig:fixed-horizon-rl-maximal-update}).

One interesting future direction is to test how far small model tuning can be pushed. 
Our experiments focus on a base model starting from width 512 and depth 8, but it's possible to consider even smaller models, such as width 128 and depth 2, to see if the learning rate transfer remains stable. 
We can also consider exploring the transfer of other hyperparameters, such as the KL regularization.

Our results also raises many open theoretical questions, in particular how one should study multistage training dynamics, and especially after an extended pretraining stage. 
Moving away from a mean field neuron based analysis proved to be quite challenging, but may be necessary to understand the dynamics of RL post-training.



\bibliography{ICLR/iclr2027_conference}
\bibliographystyle{ICLR/iclr2027_conference}

\clearpage
\appendix
\section{AI Use Disclosure}

We used OpenAI Codex to help identify and assess related literature; plan,
draft, and edit portions of the manuscript; and improve its presentation.
We also used it to discuss experimental design, develop and debug research
code, run and diagnose computational experiments, prepare figures, and analyze
and interpret results. For the GRPO scaling argument, Codex assisted in
examining the claim and developing and revising parts of the appendix proof.
The authors take responsibility for the final text, code, results, and
mathematical claims.

\section{Related Work}
\label{sec:related-work}
% PLAN: Position the width/depth parameterization, multistage training,
% GRPO objective, and optimizer diagnostics against the closest work.

\citet{yang2022tensorprogramsv} showed that maximal-update
parameterization can transfer tuned hyperparameters from small to larger
networks across width. Subsequent work studied depthwise transfer and feature
learning in residual networks~\citep{bordelon2023depthwise,yang2023tensorprogramsvi}.
\citet{dey2025completep} introduced CompleteP to combine depthwise
transfer with non-lazy learning throughout deep Transformers;
\citet{mlodozeniec2025completed} extended this line to
module-specific hyperparameters, batch size, and training duration. These
studies motivate the scaling prescription used here, but primarily evaluate
language-model pretraining rather than task-specific supervised fine-tuning
or policy optimization.

Several optimizer choices also affect observed transfer.
\citet{everett2024scaling} showed that several
parameterizations can achieve transfer when layerwise learning rates and
optimizer conventions are chosen appropriately.
\citet{kalra2026quantifying} identified the embedding
learning rate as a major factor in AdamW pretraining transfer, while
\citet{kosson2026weightdecay} found that weight decay and
warmup can stabilize width-dependent update dynamics. Related analyses
connect transfer to training horizon, landscape sharpness, and the quality
of a transferred rate rather than only the location of the
optimum~\citep{bjorck2025scaling,noci2024super,ghosh2025understanding}.
These results motivate evaluating both transfer performance and update or
stability diagnostics across training stages.

GRPO, introduced by \citet{shao2024deepseekmath}, uses
group-relative advantages with a clipped policy objective rooted in
PPO~\citep{schulman2017proximal}. \citet{yu2025dapo} proposed
DAPO, including token-level loss aggregation; our GRPO experiments use this
aggregation without adopting its full training recipe. Analyses of
response-length bias, reward normalization, and finite-group effects show
that implementation and rollout statistics can alter optimization
behavior~\citep{liu2025understandingr1,ge2026normalization,zhou2026demystifying}.
Consequently, a model-size-neutral algebraic form of the objective alone
does not guarantee that its observed best learning rate will transfer.

Most directly, \citet{lee2026completeprl} studied CompleteP
transfer and feature learning in continuous-control reinforcement learning.
Our study follows autoregressive language models through pretraining,
task-specific supervised fine-tuning, and verifiable-reward GRPO, with a
separately tuned base learning rate within each stage. Multistage
language-model pipelines and controlled studies of how pretraining
influences later reinforcement learning provide context for that
design~\citep{ouyang2022training,deepseekai2025deepseekr1,zhao2025echo}.
We examine whether a rate selected at smaller scale remains effective as
width or depth changes, and how stage transitions affect the diagnostics
underlying that transfer.

\section{Proof of the GRPO Scaling Proposition}
\label{app:grpo-scaling-proof}

Let $\theta$ be the current parameters, $q$ a prompt, and $o=(o_1,\ldots,o_{|o|})$ a completion. Write $f_\theta(q,o_{<t})_v$ for output logit $v$ at the last position of the prefix $(q,o_{<t})$. The next-token policy is
\begin{equation}
\pi_\theta(v\mid q,o_{<t})
=\frac{\exp(f_\theta(q,o_{<t})_v)}
       {\sum_{u=1}^{n_0}\exp(f_\theta(q,o_{<t})_u)},
\quad v\in[n_0].
\label{eq:grpo-autoregressive-policy}
\end{equation}
Let $\mu$ denote the autoregressive rollout policy, fixed during an
update. The token importance ratio is
\begin{equation}
r_\theta(o_t\mid q,o_{<t})
:=\frac{\pi_\theta(o_t\mid q,o_{<t})}
        {\mu(o_t\mid q,o_{<t})}.
\label{eq:grpo-importance-ratios}
\end{equation}

For a prompt $q$, sample $G\geq2$ completions $o_1,\ldots,o_G$ from $\mu$
and let $r_i=R(q,o_i)$ be their rewards. Write $|o_i|$ for the number of
valid completion tokens, excluding padding. Assume their total
$M=\sum_{i=1}^G|o_i|$ is positive. Their empirical mean is
$\bar r=G^{-1}\sum_{i=1}^G r_i$, and
$\operatorname{std}(r_{1:G})$ is their empirical standard deviation.
The group advantage is
$A_i=(r_i-\bar r)/(\operatorname{std}(r_{1:G})+\delta)$, with $\delta>0$.
Abbreviate the token ratio by
$r_{\theta,i,t}:=r_\theta(o_{i,t}\mid q,o_{i,<t})$. With
clipping threshold $\varepsilon$ (set to $0.2$ in our runs), the
empirical objective for one prompt group is
\begin{equation}
S_0(\theta;\mu\mid q)
=\frac{1}{M}\sum_{i=1}^G\sum_{t=1}^{|o_i|}
  \min\bigl\{
     r_{\theta,i,t}A_i,
     \operatorname{clip}\bigl(r_{\theta,i,t},
           1-\varepsilon,1+\varepsilon\bigr)A_i
  \bigr\}.
\label{eq:grpo-unregularized-objective}
\end{equation}
Let $\pi_{\mathrm{ref}}$ be a fixed reference policy with positive
next-token probabilities. Define the next-token KL divergence at each
sampled prefix by
\begin{equation}
D_{i,t}
:=\sum_{v=1}^{n_0}\pi_\theta(v\mid q,o_{i,<t})
\log\frac{\pi_\theta(v\mid q,o_{i,<t})}
         {\pi_{\mathrm{ref}}(v\mid q,o_{i,<t})}.
\label{eq:grpo-token-kl}
\end{equation}
For fixed $\beta\geq0$, define
\begin{equation}
S_\beta(\theta;\mu\mid q)
:=S_0(\theta;\mu\mid q)-\beta K(\theta;\mu\mid q),
\qquad
K(\theta;\mu\mid q):=\frac{1}{M}\sum_{i=1}^G\sum_{t=1}^{|o_i|}D_{i,t}.
\label{eq:grpo-token-objective}
\end{equation}
The regularizer $K$ averages next-token KL divergences over sampled rollout prefixes. In a minibatch,
DAPO-style aggregation sums the numerator and valid-token denominator
over prompt groups~\citep{yu2025dapo}. Our experiments set $\beta=0$.

\begin{proof}
We compute the token derivatives with the sampled group fixed, control them on a common high-probability forward event, and obtain the lower bound from the unclipped advantage average.

We differentiate with the sampled group and rollout policy fixed,
viewing the logits at each token occurrence as separate outputs. Let
$\Omega$ be the token indices where clipping makes the reward term
constant:
\begin{equation}
\begin{aligned}
\Omega={}&\{(i,t): A_i>0,\;r_{\theta,i,t}\geq 1+\varepsilon\}\\
&\cup\{(i,t): A_i<0,\;r_{\theta,i,t}\leq 1-\varepsilon\}.
\end{aligned}
\label{eq:grpo-clipped-region}
\end{equation}
The softmax derivative, with $\mu$ fixed, is
\begin{equation}
\begin{aligned}
\frac{\partial\log\pi_\theta(o_{i,t}\mid q,o_{i,<t})}
     {\partial f_\theta(q,o_{i,<t})_v}
&=\mathbf{1}_{\{v=o_{i,t}\}}-\pi_\theta(v\mid q,o_{i,<t}),\\
\frac{\partial r_{\theta,i,t}}
     {\partial f_\theta(q,o_{i,<t})_v}
&=r_{\theta,i,t}
  \left(\mathbf{1}_{\{v=o_{i,t}\}}-\pi_\theta(v\mid q,o_{i,<t})\right).
\end{aligned}
\label{eq:grpo-ratio-logit-derivative}
\end{equation}
Away from the clipping thresholds, this gives
\begin{equation}
\frac{\partial S_0(\theta;\mu\mid q)}
     {\partial f_\theta(q,o_{i,<t})_v}
=\frac{\mathbf{1}_{\{(i,t)\notin\Omega\}}
        A_i r_{\theta,i,t}}{M}
 \left(\mathbf{1}_{\{v=o_{i,t}\}}
       -\pi_\theta(v\mid q,o_{i,<t})\right).
\label{eq:grpo-token-logit-gradient}
\end{equation}
Summing the absolute values over $v\in[n_0]$ gives
\begin{equation}
\|\nabla_f S_0\|_1
=\frac{2}{M}
\sum_{i=1}^G\sum_{\substack{1\leq t\leq |o_i|\\(i,t)\notin\Omega}}
|A_i|r_{\theta,i,t}
\bigl(1-\pi_\theta(o_{i,t}\mid q,o_{i,<t})\bigr).
\label{eq:grpo-logit-gradient-bound}
\end{equation}
At a clipping threshold, any subgradient is a multiple between zero and one of the unclipped token derivative. Thus, at every token, its $\ell_1$ norm is at most $2|A_i|r_{\theta,i,t}/M$. Excluding threshold tokens, as in $\Omega$, preserves the lower estimate.

Similarly, differentiating the KL term gives
\begin{equation}
\frac{\partial D_{i,t}}{\partial f_\theta(q,o_{i,<t})_v}
=\pi_\theta(v\mid q,o_{i,<t})
\left(
\log\frac{\pi_\theta(v\mid q,o_{i,<t})}
         {\pi_{\mathrm{ref}}(v\mid q,o_{i,<t})}
-D_{i,t}\right).
\label{eq:grpo-kl-logit-gradient}
\end{equation}

To obtain the upper bound, fix a failure probability $\rho\in(0,1)$ and apply \cref{lem:forward-logit-bound} to each of the two policies, or three when $\beta>0$, with failure probability $\rho/3$. A union bound gives an event of probability at least $1-\rho$ for all sufficiently large $n,d$ on which a common $c>0$ bounds all their next-token probabilities below. This event is uniform over prefixes, so it also covers the sampled rollout prefixes without a further union bound over tokens. On this event,
 \begin{equation}
     c \leq r_{\theta,i,t}\leq c^{-1},
     \qquad
     1-\pi_\theta(o_{i,t}\mid q,o_{i,<t})\geq (n_0-1)c.
     \label{eq:grpo-ratio-probability-bounds}
 \end{equation}
 When $\beta>0$, we also have
 \begin{equation}
     \left|
         \log
         \frac{\pi_\theta(v\mid q,o_{i,<t})}
              {\pi_{\mathrm{ref}}(v\mid q,o_{i,<t})}
     \right|
     \leq \log(1/c)
     \qquad\text{for every }v\in[n_0].
     \label{eq:grpo-kl-log-ratio-bound}
 \end{equation}
The empirical normalization also gives
$|A_i|\leq\sqrt G$.
Summing the per-token upper estimate over all token occurrences and using \eqref{eq:grpo-kl-logit-gradient} yields
\begin{equation}
\|\nabla_f S_\beta\|_1
\leq\frac{2\sqrt G}{c}+2\beta\log(1/c).
\label{eq:grpo-regularized-gradient-bounds}
\end{equation}
The right-hand side depends on $\rho$ but not on $n,d$. Since $\rho$ was arbitrary, this proves \eqref{eq:grpo-scaling-upper}.
The normalization by $M$ removes an extra factor of response length;
the same calculation applies to DAPO minibatch aggregation.

For the lower bound, suppose the unclipped advantage average satisfies
\begin{equation}
    \frac1M\sum_{(i,t)\notin\Omega}|A_i|=\Omega_{\mathbb{P}}(1).
    \label{eq:grpo-unclipped-advantage-nondegeneracy}
\end{equation}
This condition requires reward contrast that survives clipping: equal group rewards give zero advantages, and clipping can eliminate all remaining reward-gradient contributions.

For any $\rho\in(0,1)$, choose the forward event above with failure probability $\rho/2$. By \eqref{eq:grpo-unclipped-advantage-nondegeneracy}, the displayed average exceeds some constant $a>0$ with probability at least $1-\rho/2$ for all sufficiently large $n,d$. On the intersection, \eqref{eq:grpo-logit-gradient-bound} and \eqref{eq:grpo-ratio-probability-bounds} give
\begin{equation}
    \|\nabla_f S_0\|_1
    \geq
    2(n_0-1)c^2
    \frac1M\sum_{(i,t)\notin\Omega}|A_i|
    \geq2(n_0-1)c^2a>0.
    \label{eq:grpo-gradient-lower-bound}
\end{equation}
This proves $\|\nabla_f S_0\|_1=\Omega_{\mathbb{P}}(1)$. Together with \eqref{eq:grpo-scaling-upper}, it gives \eqref{eq:grpo-scaling-conclusion}. For fixed $\beta>0$, the stated regularized nondegeneracy condition transfers this lower bound to $\|\nabla_f S_\beta\|_1$; \eqref{eq:grpo-scaling-upper} supplies its upper bound.
\end{proof}

\subsection{Probabilistic Forward Logit Bound}

For AdamW under the conditions verified below, CompleteP's initialization and output-layer learning-rate scalings imply the parameter bounds in probability used below at any fixed finite training horizon. This fixed-horizon convention agrees with the scaling analysis of \citet[Appendix D.1]{dey2025completep}. For pretrained checkpoints obtained with horizons that grow with model size, we retain the same parameter tightness conditions explicitly.

\begin{lemma}[Probabilistic Forward Logit Bound]
\label{lem:forward-logit-bound}
Consider random models with the scaled parameterization in \cref{sec:setup-scaling-framework}, with fixed base width $n_b$ and vocabulary size $n_0\geq2$. Here $\gamma_{d+1}\in\mathbb{R}^n$ is the trainable gain vector of the final RMSNorm, applied after the $d$ Transformer blocks and before the readout matrix $W_{d+1}$; each gain rescales one normalized hidden coordinate. Suppose that, as $n,d\to\infty$,
\begin{equation}
    \|\gamma_{d+1}\|_\infty=O_{\mathbb{P}}(1),
    \qquad
    \max_{v\in[n_0]}
    \left(\frac{1}{n}\sum_{j=1}^{n}(W_{d+1})_{vj}^{2}\right)^{1/2}
    =O_{\mathbb{P}}(1).
    \label{eq:forward-readout-bounds}
\end{equation}
Then, for every $\rho\in(0,1)$, there is a constant $B<\infty$, independent of $n,d$, such that, for all sufficiently large $n,d$, with probability at least $1-\rho$ every prefix $(q,o_{<t})$ simultaneously satisfies
\begin{equation}
    \max_{v\in[n_0]}|f_\theta(q,o_{<t})_v|\leq B,
    \qquad
    \max_{v\in[n_0]}f_\theta(q,o_{<t})_v
    -\min_{v\in[n_0]}f_\theta(q,o_{<t})_v\leq2B.
    \label{eq:forward-logit-range}
\end{equation}
On the same event, for every prefix and $v\in[n_0]$,
\begin{equation}
    c\leq\pi_\theta(v\mid q,o_{<t})\leq1-(n_0-1)c,
    \qquad c:=\frac{e^{-2B}}{n_0}>0.
    \label{eq:forward-probability-bound}
\end{equation}
Thus the logits are bounded in probability uniformly over prefixes. The constants $B,c$ may depend on $\rho$, but not on width, depth, or the prefix.
\end{lemma}

\begin{proof}
We bound the forward pass on a high-probability parameter event, then justify that event under fixed-horizon CompleteP training.

Fix $\rho\in(0,1)$. By \eqref{eq:forward-readout-bounds} and a union bound, there are $C_\gamma,C_W>0$ such that, for all sufficiently large $n,d$, both norms are at most $C_\gamma,C_W$, respectively, with probability at least $1-\rho$. Set $B:=n_bC_WC_\gamma$.

On this event, let $h$ be the final hidden vector for any prefix, and write $\|h\|_{\mathrm{rms}}=\|h\|_2/\sqrt n$ and $f_v:=f_\theta(q,o_{<t})_v$. By the definition of RMSNorm and $\varepsilon_{\mathrm{rms}}>0$, $\|h^{\mathrm{RN}}\|_{\mathrm{rms}}\leq\|\gamma_{d+1}\|_\infty\leq C_\gamma$. Cauchy--Schwarz therefore gives
\begin{equation}
    |f_v|
    =\left|\frac{n_b}{n}\sum_{j=1}^{n}(W_{d+1})_{vj}h_j^{\mathrm{RN}}\right|
    \leq n_b
    \left(\frac1n\sum_{j=1}^{n}(W_{d+1})_{vj}^{2}\right)^{1/2}
    \|h^{\mathrm{RN}}\|_{\mathrm{rms}}
    \leq B.
    \label{eq:forward-readout-cauchy-schwarz}
\end{equation}
The logit range is at most $2B$, and the softmax satisfies $\pi_\theta(v\mid q,o_{<t})\geq e^{-B}/(n_0e^B)=c$. Summing over the other $n_0-1$ tokens gives the upper probability bound. These estimates hold for every prefix on the same event, without independence between weights and hidden representations. This proves \eqref{eq:forward-logit-range}--\eqref{eq:forward-probability-bound}.

To verify the parameter tightness under fixed-horizon CompleteP training, use unit initial final gains, centered readout entries of variance $\sigma^2$, and AdamW with zero initial moments, finite gradients, positive $\epsilon$, and fixed $0\leq\beta_1<1$, $\beta_1^2<\beta_2<1$. Assume nonexpansive weight decay, $|1-\eta\lambda|\leq1$, and nonnegative base learning rates whose sum over the fixed horizon $T$ is bounded independently of $n,d$. The moment parameters in \cref{tab:hparams} satisfy these inequalities.

For Adam's bias-corrected first and second gradient moments $\widehat m_s,\widehat v_s$ at one coordinate, weighted Cauchy--Schwarz on their geometric weighted sums gives
\begin{equation}
    \frac{|\widehat m_s|}{\sqrt{\widehat v_s}+\epsilon}
    \leq
    \left(\frac{1}{1-\beta_2}
        \sum_{k=0}^{s-1}\left(\frac{\beta_1^2}{\beta_2}\right)^k
    \right)^{1/2}
    \leq
    \frac{1}{\sqrt{(1-\beta_2)(1-\beta_1^2/\beta_2)}}
    =:C_{\mathrm{Adam}}.
    \label{eq:forward-adam-coordinate-bound}
\end{equation}
Here the bias-correction factors are bounded using $(1-\beta_1)/(1-\beta_1^s)\leq1$ and $1-\beta_2^s\leq1$; if $\widehat v_s=0$, the update is zero. CompleteP assigns $\eta_b(s)$ to the readout and final gains, so each coordinate update has magnitude at most $C_{\mathrm{Adam}}\eta_b(s)$. By the triangle inequality and nonexpansive decay, each norm in \eqref{eq:forward-readout-bounds} increases from its initial value by at most $C_{\mathrm{Adam}}\sum_{s=1}^T\eta_b(s)$. Initially the gain norm is one, and each readout row has expected squared RMS norm $\sigma^2$. Markov's inequality and fixed $n_0$ give tightness of the maximum row norm. Thus \eqref{eq:forward-readout-bounds} holds uniformly over the fixed horizon, so the preceding forward-pass argument applies.
\end{proof}

\vfill

\section{Maximal Update and Learning Rate Transfer}
\label{app:maximal-update}

\begin{figure}[H]
    \setlength{\abovecaptionskip}{-8pt}
    \centering
    \includegraphics[width=\textwidth,height=0.44\textwidth]{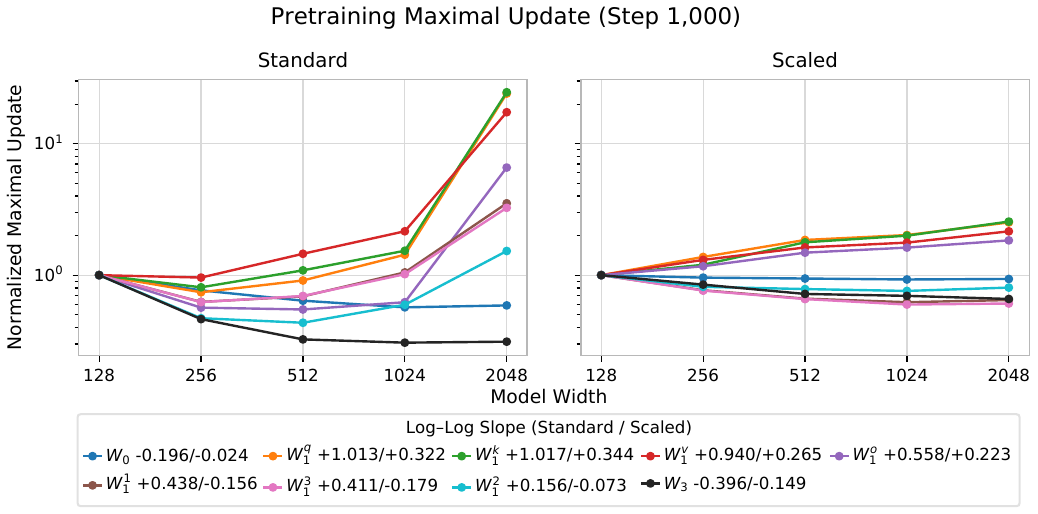}
    \caption{
    The scaled parameterization's (right) maximal update effects vary substantially less with width after 1,000 steps of pretraining, while the standard parameterization (left) shows much more variation.
    Here we measure a normalized version of the maximal update effect $\widehat M_W(n) = M_W(n)/M_W(128)$ from \eqref{eq:maximal-update-effect}.
    %
    % Selected-matrix update effects after 1,000 steps of depth-two
    % pretraining. For each selected matrix $W$, the ordinate is
    % $\widehat M_W(n)=M_W(n)/M_W(128)$; the internal-matrix effect $M_W$ is
    % defined in \eqref{eq:maximal-update-effect}, with the embedding and
    % readout treated analogously. Each branch updates one matrix for 20
    % optimizer steps while freezing the remaining parameters.
    % The standard parameterization is on the left and the scaled parameterization
    % on the right, with a shared vertical axis. Bars show descriptive
    % dispersion across four data-order replicas.
    }
    \label{fig:pretrain-maximal-update}
\end{figure}

At fixed depth, maximal update means that the feature change induced by a single weight matrix neither vanishes nor grows with width~\citep{yang2021feature,yang2022tensorprogramsv}.
The same base learning rate can then produce feature changes of comparable magnitude in models of different widths.
After 1,000 steps of pretraining, the update effects vary substantially less with width under the scaled parameterization than under the standard parameterization (\cref{fig:pretrain-maximal-update}).
This pattern persists during RL on GSM8K-Aug and WikiSQL when the pretraining horizon is fixed across widths (\cref{fig:fixed-horizon-rl-maximal-update}).

\begin{figure}[H]
    \setlength{\abovecaptionskip}{-8pt}
    \centering
    \includegraphics[width=\textwidth,height=0.44\textwidth]{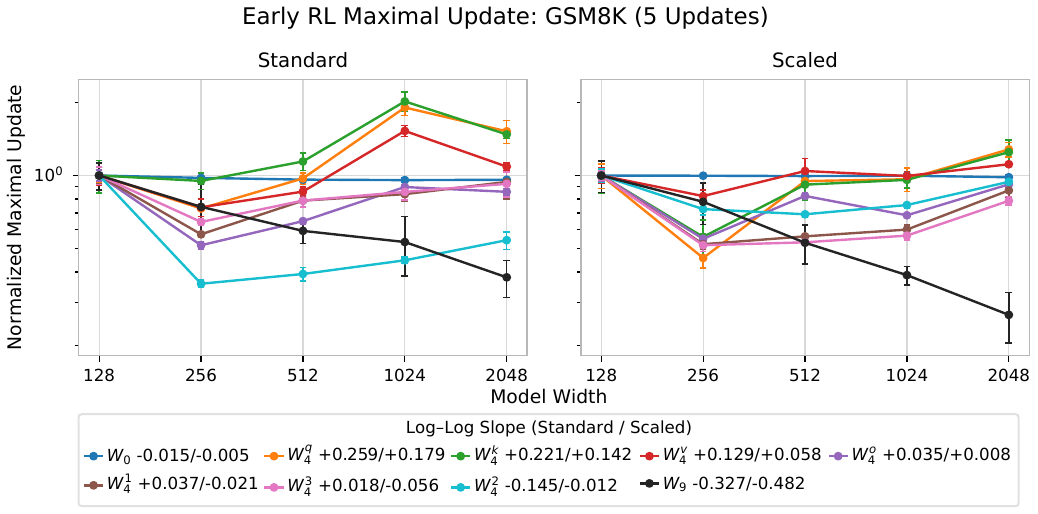}
    \caption{Normalized maximal update effects after five GRPO updates from depth-eight GSM8K-Aug SFT checkpoints. With 20 pretraining tokens per parameter, the dependence on width varies across parameter groups under both the standard (left) and scaled (right) parameterizations. Each effect is normalized to its value at width 128.}
    \label{fig:early-rl-maximal-update}
\end{figure}

With a pretraining budget of 20 tokens per parameter~\citep{hoffmann2022training}, wider models reach RL after more pretraining steps.
Differences in the measured updates can therefore reflect both width and training history, especially as finite-width effects accumulate over long horizons~\citep{bordelon2024finite}.
In this setting, the scaled parameterization shows more consistent maximal update across widths compared to standard parameterization (\cref{fig:early-rl-maximal-update}), albeit this advantage is less significant than under the fixed pretraining horizon setting (\cref{fig:fixed-horizon-rl-maximal-update}).

The GSM8K-Aug sweeps show that the rate selected at width 512 remains effective at larger widths even when individual update effects vary with width (\cref{tab:grpo-transfer-range-log-lr,fig:early-rl-maximal-update}).
These results suggest that maximal update can be a sufficient criterion for transfer without being a necessary one.

\section{Sharpness and Learning Rate Transfer}
\label{app:early-rl-base-lr-boundaries}

With a pretraining budget of 20 tokens per parameter, wider models train for longer and the maximal update effects on GSM8K-Aug vary across parameter groups (\cref{fig:early-rl-maximal-update}).
\citet{noci2024super} relate learning rate transfer to the consistency of sharpness across model sizes. We therefore ask whether local curvature imposes similar constraints on the base learning rate across widths in this setting.

We measure sharpness after five GRPO warmup updates from each task's SFT checkpoints. Let $H_W$ be the Hessian of the loss with respect to a selected weight matrix $W$, and let $D_W$ be the diagonal Adam denominator, held fixed during measurement. The Adam sharpness is the largest eigenvalue of the preconditioned Hessian,
\begin{equation}
  \lambda_{\max}\left(D_W^{-1/2} H_W D_W^{-1/2}\right).
  \label{eq:adam-preconditioned-sharpness}
\end{equation}
For a simple gradient step, the positive-curvature threshold would be twice
the reciprocal of this eigenvalue. The plotted estimates instead use a
frozen-denominator, momentum-aware AdamW local linearization, including
weight decay, to obtain a positive-curvature flip boundary for each selected
matrix's effective learning rate. We divide by the parameter-group learning
rate multiplier in \cref{tab:scaling-prescriptions} to express that boundary
in base-learning-rate units. Negative-curvature modes can preclude a strict
all-mode local stability interval, so these estimates are not measured
maximum stable learning rates of the full optimizer.

\begin{figure}[H]
    \setlength{\abovecaptionskip}{-8pt}
    \centering
    \includegraphics[width=\textwidth,height=0.44\textwidth]{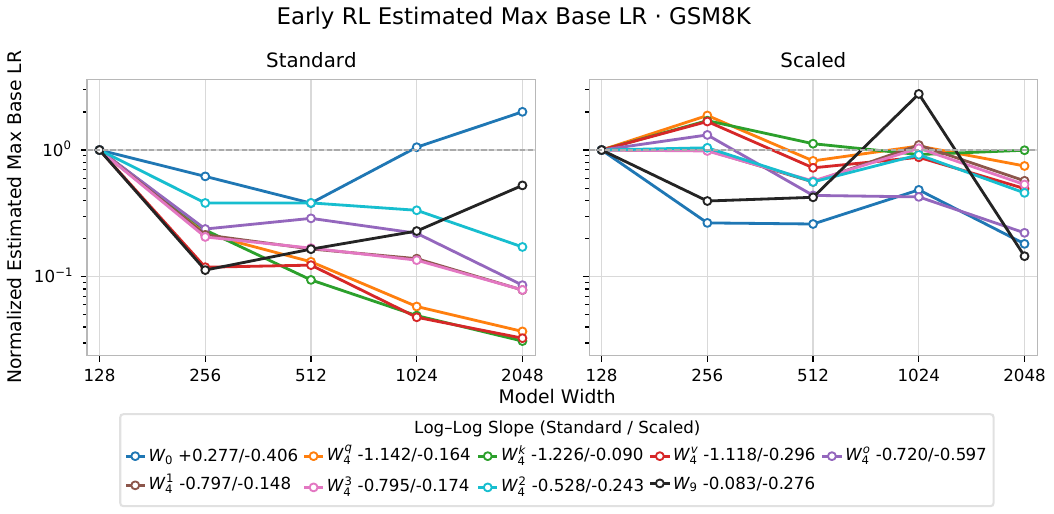}
    \caption{Estimated base learning-rate boundaries after five GRPO warmup updates on GSM8K-Aug. Each matrix's boundary is normalized to its value at width 128 within the standard (left) or scaled (right) parameterization. Open markers indicate that the estimate is not a strict all-mode local stability interval.}
    \label{fig:early-rl-max-base-lr}
\end{figure}

\begin{figure}[H]
    \setlength{\abovecaptionskip}{-8pt}
    \centering
    \includegraphics[width=\textwidth,height=0.44\textwidth]{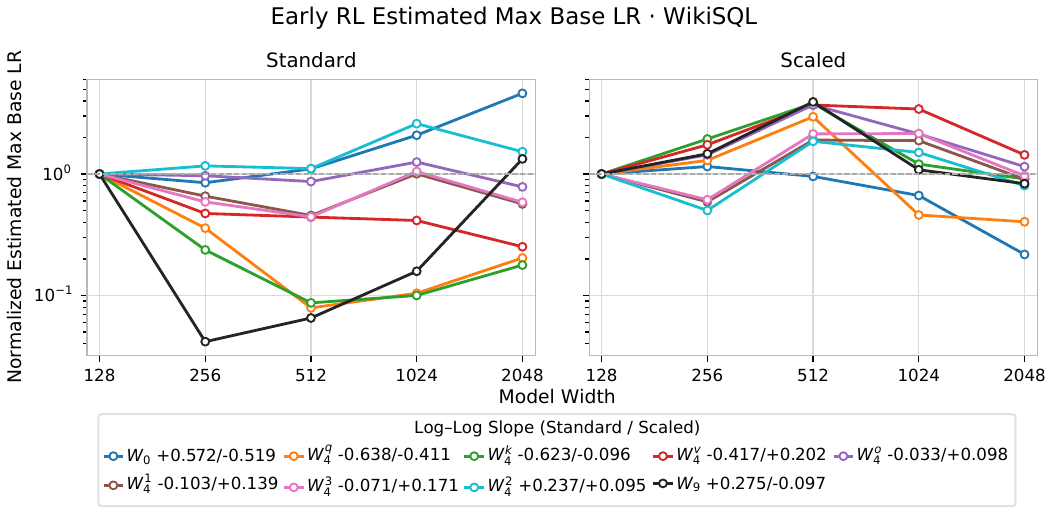}
    \caption{Estimated base learning-rate boundary after five GRPO warmup
    updates on WikiSQL. Each selected-matrix positive-curvature flip boundary
    is normalized to its width-128 value within each parameterization, as in
    \cref{fig:early-rl-max-base-lr}. Several scaled curves vary appreciably
    with width. Open markers indicate that the boundary is not a strict
    all-mode local stability interval.}
    \label{fig:early-rl-wikisql-max-base-lr}
\end{figure}

On GSM8K-Aug, the log--log slopes of the estimated boundaries are closer to zero under scaling for all seven hidden matrices (\cref{fig:early-rl-max-base-lr}). This gives further support for using the same base learning rate across widths even when the pretraining horizon grows with model size.
On WikiSQL, scaling also reduces the width dependence of the query, key, and value projections, though several boundaries still vary appreciably with width (\cref{fig:early-rl-wikisql-max-base-lr}).
The reward sweeps show directly that a rate selected at width 512 remains effective at larger widths on both tasks (\cref{tab:grpo-transfer-range-log-lr,fig:wikisql-grpo-lr-transfer}).

% \FloatBarrier

\section{Additional GRPO Learning-Rate Sweeps}
\label{app:grpo-lr-sweeps}

We run each GRPO learning-rate sweep with three random seeds at widths below 3072. At width 3072, compute constraints limit us to at most two seeds for the 3.6B-parameter model.

\begin{figure}[h]
    \setlength{\abovecaptionskip}{-8pt}
    \centering
    \includegraphics[width=\textwidth]{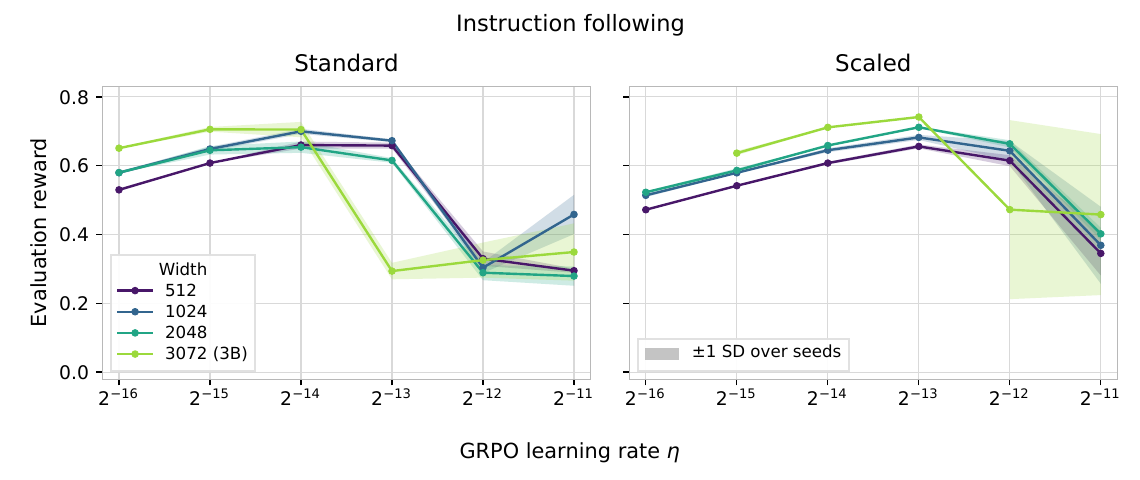}
    \caption{GRPO learning-rate sweeps for instruction following under
    standard parameterization (left) and scaled parameterization (right).
    Colors denote model width. Lines show mean reward, and bands span one standard deviation on either side of the mean where multiple seeds are available.}
    \label{fig:if-grpo-lr-transfer}
\end{figure}

\begin{figure}[h]
    \setlength{\abovecaptionskip}{-8pt}
    \centering
    \includegraphics[width=\textwidth]{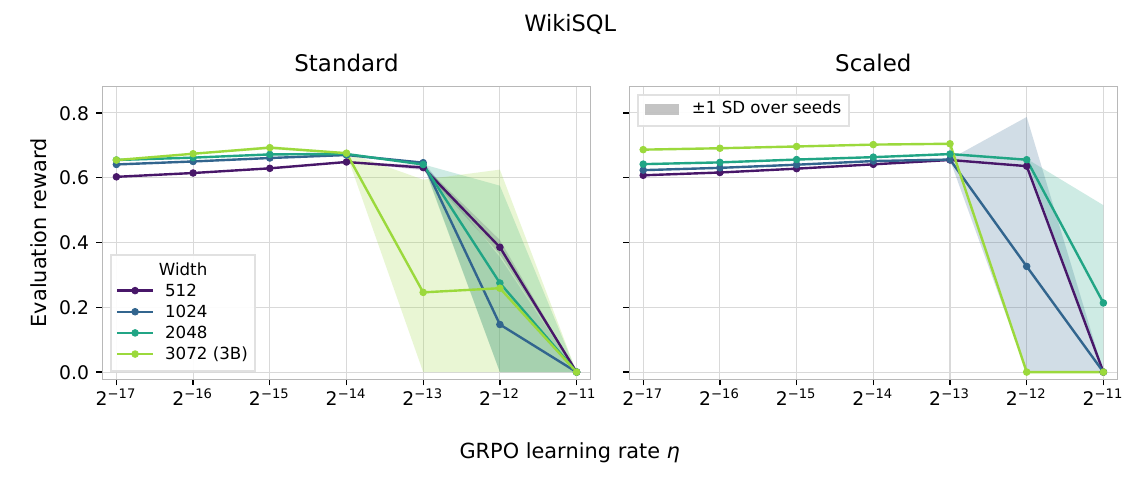}
    \caption{GRPO learning-rate sweeps on WikiSQL. Standard
    parameterization is shown on the left and the scaled parameterization
    on the right. Colors denote model width. Lines show mean reward, and bands span one standard deviation on either side of the mean where multiple seeds are available.}
    \label{fig:wikisql-grpo-lr-transfer}
\end{figure}

\Cref{fig:if-grpo-lr-transfer,fig:wikisql-grpo-lr-transfer} show the instruction-following and WikiSQL sweeps at widths 512, 1024, 2048, and 3072.
At a base learning rate of $2^{-11}$, the scaled models earn higher mean instruction-following rewards than the standard models at widths 512, 2048, and 3072.

\begin{table}[!htbp]
    \centering
    \caption{Regret and held-out reward by task when transferring the GRPO learning rate (LR) selected at width 512 to each larger model.}
    \label{tab:mean-regret-all-tasks}
    \small
    \setlength{\tabcolsep}{2pt}
    \begin{tabular*}{\linewidth}{@{\extracolsep{\fill}}llrrrl@{}}
        \toprule
        Width & Param. & Regret / SD $\downarrow$ & \shortstack[r]{Normalized\\regret $\downarrow$}
            & \shortstack[r]{Reward at\\selected LR} & Best reward at LR \\
        \midrule
        \multicolumn{6}{@{}l}{\textbf{NuminaMath-CoT}} \\
        1024 & Standard & 2.8 & 274.77\% & $0.028 \pm 0.027$ & $0.104 \pm 0.002$ at $2^{-14}$ \\
             & \textbf{Scaled} & \textbf{0} & \textbf{0\%} & \boldmath$0.103 \pm 0.004$ & \textbf{Same LR} \\
        2048 & Standard & 2.9 & 37.57\% & $0.084 \pm 0.010$ & $0.116 \pm 0.004$ at $2^{-14}$ \\
             & \textbf{Scaled} & \textbf{1.2} & \textbf{7.80\%} & \boldmath$0.111 \pm 0.006$ & {\boldmath$0.120 \pm 0.005$} at $2^{-12}$ \\
        3072 & Standard & (collapsed) & - & - & - \\
             & \textbf{Scaled} & \textbf{0} & \textbf{0\%} & \boldmath$0.1445 \pm 0.001$ & \textbf{Same LR} \\
        \midrule
        \multicolumn{6}{@{}l}{\textbf{GSM8K-Aug}} \\
        1024 & Standard & 0 & 0\% & $0.377 \pm 0.003$ & Same LR \\
             & \textbf{Scaled} & \textbf{0.2} & \textbf{0.19\%} & \boldmath$0.374 \pm 0.002$ & {\boldmath$0.375 \pm 0.003$} at $2^{-14}$ \\
        2048 & Standard & 0 & 0\% & $0.393 \pm 0.007$ & Same LR \\
             & \textbf{Scaled} & \textbf{0} & \textbf{0\%} & \boldmath$0.383 \pm 0.002$ & \textbf{Same LR} \\
        3072 & Standard & 2.8 & 3.09\% & $0.438 \pm 0.003$ & $0.452 \pm 0.004$ at $2^{-15}$ \\
             & \textbf{Scaled} & \textbf{0} & \textbf{0\%} & \boldmath$0.445 \pm 0.001$ & \textbf{Same LR} \\
        \midrule
        \multicolumn{6}{@{}l}{\textbf{KodCode}} \\
        1024 & Standard & 8.8 & $\approx 1{,}540\%$ & $0.00908 \pm 0.016$ & $0.149 \pm 0.003$ at $2^{-14}$ \\
             & \textbf{Scaled} & \textbf{0} & \textbf{0\%} & \boldmath$0.200 \pm 0.007$ & \textbf{Same LR} \\
        2048 & Standard & 2.7 & 281.72\% & $0.052 \pm 0.055$ & $0.198 \pm 0.000$ at $2^{-14}$ \\
             & \textbf{Scaled} & \textbf{0} & \textbf{0\%} & \boldmath$0.206 \pm 0.005$ & \textbf{Same LR} \\
        3072 & Standard & 30.9 & $\approx 4{,}270\%$ & $0.00544 \pm 0.007$ & $0.238 \pm 0.004$ at $2^{-14}$ \\
             & \textbf{Scaled} & \textbf{0} & \textbf{0\%} & \boldmath$0.244 \pm 0.010$ & \textbf{Same LR} \\
        \midrule
        \multicolumn{6}{@{}l}{\textbf{WikiSQL}} \\
        1024 & Standard & 0 & 0\% & $0.670 \pm 0.001$ & Same LR \\
             & \textbf{Scaled} & \textbf{0} & \textbf{0\%} & \boldmath$0.656 \pm 0.001$ & \textbf{Same LR} \\
        2048 & Standard & 0 & 0\% & $0.673 \pm 0.002$ & Same LR \\
             & \textbf{Scaled} & \textbf{0} & \textbf{0\%} & \boldmath$0.673 \pm 0.003$ & \textbf{Same LR} \\
        3072 & Standard & 3.0 & 2.52\% & $0.676 \pm 0.003$ & $0.693 \pm 0.005$ at $2^{-15}$ \\
             & \textbf{Scaled} & \textbf{0} & \textbf{0\%} & \boldmath$0.705 \pm 0.001$ & \textbf{Same LR} \\
        \midrule
        \multicolumn{6}{@{}l}{\textbf{Instruction following}} \\
        1024 & Standard & 0 & 0\% & $0.700 \pm 0.007$ & Same LR \\
             & \textbf{Scaled} & \textbf{0} & \textbf{0\%} & \boldmath$0.682 \pm 0.007$ & \textbf{Same LR} \\
        2048 & Standard & 0 & 0\% & $0.654 \pm 0.017$ & Same LR \\
             & \textbf{Scaled} & \textbf{0} & \textbf{0\%} & \boldmath$0.712 \pm 0.002$ & \textbf{Same LR} \\
        3072 & Standard & 0.0 & 0.10\% & $0.705 \pm 0.022$ & $0.706 \pm 0.007$ at $2^{-15}$ \\
             & \textbf{Scaled} & \textbf{0} & \textbf{0\%} & \textbf{0.742} (1 seed) & \textbf{Same LR} \\
        \bottomrule
    \end{tabular*}

    \vspace{3pt}
    \begin{minipage}{\linewidth}
        \footnotesize
        \emph{Same LR} means the rate selected at width 512 also attained the best reward at the indicated width for that task and parameterization.
    \end{minipage}
\end{table}

\newpage
\section{Further training details}
\label{sec:training-details}

\subsection{Dataset Links}
\label{sec:dataset-links}

The datasets described in \cref{sec:rl-hyperparameter-transfer} are available at:
\begin{itemize}
    \item GSM8K-Aug: \url{https://huggingface.co/datasets/zen-E/GSM8k-Aug}
    \item Instruction-following RL prompts: \url{https://huggingface.co/datasets/allenai/IF_multi_constraints_upto5}
    \item Instruction-following SFT responses: \url{https://huggingface.co/datasets/UniLu/IF_multi_constraints_upto5_SFT}
    \item KodCode-Light-RL-10K: \url{https://huggingface.co/datasets/KodCode/KodCode-Light-RL-10K}
\end{itemize}

\newcommand{\sci}[2]{\ensuremath{#1{\times}10^{#2}}}
\newcommand{\pw}[1]{\ensuremath{2^{#1}}}

\begin{table*}[t]
\centering
\caption{Training hyperparameters for the three stages. Unless noted, settings
are shared by the standard-parameterization (SP) and CompleteP (CP) arms.
For CP, $\eta_0$ and $\lambda_0$ denote the \emph{base} learning rate and
weight decay before CompleteP's parameter-specific scaling. Task-dependent
values are listed in Table~\ref{tab:task-hparams}; per-model pretraining
budgets in Table~\ref{tab:pretrain-models}.}
\label{tab:hparams}
\footnotesize
\setlength{\tabcolsep}{4pt}
\resizebox{\textwidth}{!}{%
\begin{tabular}{@{}llll@{}}
\toprule
 & \textbf{Pretraining} & \textbf{SFT} & \textbf{GRPO} \\
\midrule
\multicolumn{4}{@{}l}{\textit{Data and objective}} \\
Data & FineWeb-Edu (\texttt{sample-10BT}) & prompt--response pairs & prompts + verifiable reward \\
Objective & next-token CE & CE on response tokens & clipped policy gradient (DAPO) \\
Initialization & random & pretrained checkpoint & selected SFT checkpoint \\
Sequence length & 2{,}048 (packed) & 512--1{,}536 & prompt 256--1{,}024, compl.\ 128--1{,}024 \\
\midrule
\multicolumn{4}{@{}l}{\textit{Optimization}} \\
Optimizer & \multicolumn{3}{l}{AdamW ($\beta_1{=}0.9$, $\beta_2{=}0.999$, $\epsilon{=}10^{-8}$)} \\
LR schedule & \multicolumn{3}{l}{linear warmup, cosine decay to a fixed fraction of the peak} \\
Warmup steps & 500 & 100--200 & 100 \\
LR grid & $\{5, 10, 30\}{\times}10^{-4}$ & $\{1, 3, 5, 10, 30\}{\times}10^{-4}$ & $2^{-k}$, $k\in\{9,\dots,19\}$ \\
Weight decay & (Table~\ref{tab:pretrain-models}) & 0.01 & 0 \\
Grad.\ clip (global norm) & 1.0 & none & 1.0 \\
Global batch & 256 seq.\ (0.52M tokens) & 128 or 256 seq. & 128 completions (16 prompts ${\times}\,G$) \\
Training steps & 9.7k--57.2k (Table~\ref{tab:pretrain-models}) & 400--5{,}000 & 500--5{,}000 \\
Precision & \multicolumn{3}{l}{bf16 mixed precision, activation checkpointing} \\
Hardware & $8\times$ GPU & $2\times$ GPU & $2\times$ GPU \\
\midrule
\multicolumn{4}{@{}l}{\textit{GRPO-specific}} \\
Group size $G$ & -- & -- & 8 \\
Sampling & -- & -- & $T{=}1.0$, top-$p{=}1.0$, no top-$k$ \\
Clip threshold $\varepsilon$ & -- & -- & 0.2 \\
KL coefficient $\beta$ & -- & -- & 0 (no reference model) \\
Advantage & -- & -- & group-normalized (mean/std over $G$) \\
Importance ratio & -- & -- & token-level \\
Updates per rollout batch & -- & -- & 1 (on-policy) \\
\bottomrule
\end{tabular}}
\end{table*}

\begin{table}[t]
\centering
\caption{Pretraining budgets and CompleteP base weight decay for each model
size. The models in this table share the Llama-3 block (RMSNorm, SwiGLU, RoPE
$\theta{=}5{\times}10^{5}$), 32 query heads with 8 KV heads of dimension 64,
MLP width 8{,}192, the Llama-3.2 tokenizer (vocabulary 128{,}256), and
untied input/output embeddings; width $d$ and depth $L$ are varied.
Tokens $=$ steps $\times$ 256 $\times$ 2{,}048. CompleteP
scales the hidden-matrix decay as $\lambda_0\,d/d_0$ with $d_0{=}512$, so the
effective decay depends only on depth (0.114, 0.092, 0.077 for
$L{=}8,12,16$); SP uses $\lambda{=}0.1$ throughout.}
\label{tab:pretrain-models}
\small
\begin{tabular}{@{}rrrrc@{}}
\toprule
$d$ & $L$ & Steps & Tokens & CP $\lambda_0$ \\
\midrule
512  & 8  & 9{,}650  & 5.1B  & 0.114 \\
512  & 12 & 11{,}970 & 6.3B  & 0.092 \\
512  & 16 & 14{,}291 & 7.5B  & 0.077 \\
1024 & 8  & 19{,}301 & 10.1B & 0.057 \\
1024 & 12 & 23{,}941 & 12.6B & 0.046 \\
1024 & 16 & 28{,}581 & 15.0B & 0.038 \\
2048 & 8  & 38{,}601 & 20.2B & 0.028 \\
2048 & 12 & 47{,}882 & 25.1B & 0.023 \\
2048 & 16 & 57{,}163 & 30.0B & 0.019 \\
\bottomrule
\end{tabular}
\end{table}

\begin{table*}[t]
\centering
\caption{Task-specific post-training settings and learning-rate sweeps
(depth $L{=}8$, widths $d\in\{512,1024,2048\}$). NuminaMath is
NuminaMath-CoT, IF is multi-constraint instruction following (up to five
constraints), KodCode is the easy split of KodCode-Light-RL-10K. The SFT
grids shown are for widths 512 and 1024 under SP and width 512 under CompleteP.
GRPO sweeps every power of two in the listed interval at each width; at
$d{\le}1024$ a coarser decade grid
($10^{-6}$--$10^{-3}$) was run first. Rewards are binary except IF, which
uses the fraction of constraints satisfied. Other GRPO settings are fixed as
in Table~\ref{tab:hparams}.}
\label{tab:task-hparams}
\footnotesize
\setlength{\tabcolsep}{4pt}
\resizebox{\textwidth}{!}{%
\begin{tabular}{@{}lccccc@{}}
\toprule
 & \textbf{GSM8K-Aug} & \textbf{NuminaMath} & \textbf{WikiSQL} & \textbf{IF} & \textbf{KodCode} \\
\midrule
\multicolumn{6}{@{}l}{\textit{Supervised finetuning} (learning rates in units of $10^{-4}$)} \\
Steps & 3{,}000 & 5{,}000 & 1{,}000 & 1{,}000 & 400 \\
Global batch (sequences) & 256 & 128 & 256 & 128 & 128 \\
Max sequence length & 512 & 1{,}024 & 512 & 1{,}536 & 1{,}024 \\
Warmup steps & 200 & 200 & 200 & 100 & 100 \\
LR grid & $\{5, 10, 30\}$ & $\{5, 10, 30\}$ & $\{1, 5, 10\}$ & $\{1, 3, 5, 10\}$ & $\{1, 3, 10\}$ \\
Selected LR, CP (all $d$) & 30 & 30 & 5 & 5 & 10 \\
Selected LR, SP ($d{=}512/1024/2048$) & 10 / 5 / 5 & 10 / 10 / 5 & 5 / 5 / 5 & 5 / 5 / 5 & 10 / 3 / 5 \\
\midrule
\multicolumn{6}{@{}l}{\textit{GRPO}} \\
Steps & 3{,}000 & 500 & 3{,}000 & 1{,}000 & 1{,}000 \\
Max prompt / completion tokens & 512 / 256 & 512 / 1{,}024 & 256 / 128 & 512 / 1{,}024 & 1{,}024 / 512 \\
LR grid & $[\pw{-15}, \pw{-9}]$ & $[\pw{-15}, \pw{-11}]$ & $[\pw{-15}, \pw{-11}]$ & $[\pw{-15}, \pw{-10}]$ & $[\pw{-15}, \pw{-9}]$ \\
Reward & final answer & boxed answer & SQL exact match & constraints satisfied & unit tests pass \\
\bottomrule
\end{tabular}}
\end{table*}

\end{document}